\documentclass[10pt,journal,compsoc]{IEEEtran}

\usepackage{algorithm}
\usepackage{algpseudocode}
\usepackage{listings}
\ifCLASSOPTIONcompsoc
  \usepackage[nocompress]{cite}
\else
  \usepackage{cite}
\fi

\usepackage[T1]{fontenc}
\usepackage[utf8]{inputenc}

\usepackage{amsmath}
\usepackage{amssymb}
\usepackage{amsfonts}
\usepackage{bm}
\usepackage{upgreek}
\usepackage{mathrsfs}
\usepackage{graphicx}
\graphicspath{{figs/}}

\usepackage[table]{xcolor}   %
\usepackage{array}
\usepackage{multirow}
\usepackage{makecell}        %
\usepackage{booktabs}
\usepackage{tabularx}
\newcommand{\dashedmidrule}{\noalign{\vskip\aboverulesep
  \hbox to\linewidth{\xleaders\hbox to 2.4pt{\hss\vrule height 0.25pt depth 0.25pt width 1.2pt\hss}\hfill}
  \vskip\belowrulesep}}
\usepackage{adjustbox}

\usepackage{enumitem}
\setlist[itemize]{leftmargin=*,topsep=2pt,itemsep=2pt,parsep=0pt}
\setlist[enumerate]{leftmargin=*,topsep=2pt,itemsep=2pt,parsep=0pt}

\usepackage{url}
\usepackage{xspace}
\usepackage{pifont}
\usepackage{soul}

\definecolor{bestcolor}{HTML}{A9D18E}    %
\definecolor{sbestcolor}{HTML}{E2EFDA}   %
\newcommand{\best}[1]{\textbf{#1}}
\newcommand{\sbest}[1]{\underline{#1}}
\newcommand{\mbest}[1]{\cellcolor{bestcolor}#1}
\newcommand{\msbest}[1]{\cellcolor{sbestcolor}#1}

\definecolor{lightblue}{rgb}{0.0, 0.6, 1.0}
\definecolor{darkgreen}{rgb}{0.0, 0.6, 0.0}
\definecolor{lightgreen}{rgb}{0.0, 0.0, 0.0}
\definecolor{lightred}{rgb}{0.7, 0.7, 0.7}
\definecolor{lightlightgray}{rgb}{0.8, 0.8, 0.8}
\definecolor{linkblue}{rgb}{0.21, 0.49, 0.74}
\definecolor{softred}{rgb}{0.8, 0.2, 0.2}
\definecolor{softgreen}{rgb}{0.0, 0.5, 0.0}
\definecolor{gray}{RGB}{155, 155, 155}

\definecolor{our_red}{RGB}{232,157,160}
\definecolor{our_blue}{RGB}{136,206,230}
\definecolor{our_orange}{RGB}{246,200,168}
\definecolor{our_green}{RGB}{178,211,164}

\newcolumntype{C}{>{\centering\arraybackslash}m{1.3cm}}
\newcolumntype{Y}{>{\centering\arraybackslash}X}
\newcolumntype{Z}{>{\raggedright\arraybackslash\fontsize{6.4pt}{7.2pt}\selectfont}X}
\newcolumntype{x}[1]{>{\centering\arraybackslash}p{#1pt}}
\newcolumntype{y}[1]{>{\raggedright\arraybackslash}p{#1pt}}
\newcolumntype{z}[1]{>{\raggedleft\arraybackslash}p{#1pt}}

\newlength\savewidth

\makeatletter
\DeclareRobustCommand\onedot{\futurelet\@let@token\@onedot}
\def\@onedot{\ifx\@let@token.\else.\null\fi\xspace}

\makeatother

\usepackage[breaklinks=true,colorlinks=true,linkcolor=linkblue,
            citecolor=linkblue,urlcolor=linkblue]{hyperref}
\usepackage[noabbrev,nameinlink,capitalize]{cleveref}
\crefname{section}{Sec.}{Secs.}
\Crefname{section}{Section}{Sections}
\crefname{table}{Tab.}{Tabs.}
\Crefname{table}{Table}{Tables}
\crefname{figure}{Fig.}{Figs.}
\Crefname{figure}{Figure}{Figures}
\crefname{appendix}{App.}{Apps.}
\Crefname{appendix}{Appendix}{Appendices}

\makeatletter
\long\def\@IEEEtitleabstractindextextbox#1{\parbox{0.922\textwidth}{#1}}
\makeatother

\makeatletter\newcommand{\setcaptype}[1]{\def\@captype{#1}}\makeatother

\hypersetup{
  pdftitle={SparkVSR++: Interactive Video Super-Resolution via Adaptive Keyframe Propagation},
  pdfauthor={Jiongze Yu, Xiangbo Gao, Pooja Verlani, Akshay Gadde, Yilin Wang, Balu Adsumilli, Ming-Hsuan Yang, Zhengzhong Tu}
}

\begin{document}

\title{\fontsize{22}{26}\selectfont SparkVSR++: Interactive Video Super-Resolution\\via Adaptive Keyframe Propagation}

\author{Jiongze~Yu,
        Xiangbo~Gao,
        Pooja~Verlani,
        Akshay~Gadde,\\
        Yilin~Wang,
        Balu~Adsumilli,
        Ming-Hsuan~Yang,
        and~Zhengzhong~Tu%
\IEEEcompsocitemizethanks{%
\IEEEcompsocthanksitem J. Yu, X. Gao, and Z. Tu are with Texas A\&M University,
College Station, TX 77843, USA. E-mail: \{yjz, tzz\}@tamu.edu. \textit{(Corresponding author: Zhengzhong Tu.)}
\IEEEcompsocthanksitem P. Verlani, A. Gadde, Y. Wang, and B. Adsumilli are with
YouTube, Google, USA.
\IEEEcompsocthanksitem M.-H. Yang is with the University of California at Merced,
Merced, CA 95343, USA.
\IEEEcompsocthanksitem Google supported this work in part. The NVIDIA Academic Grant Program provided GPUs to Texas A\&M University.
\IEEEcompsocthanksitem This article extends our ECCV 2026 paper~\cite{yu2026sparkvsr}. Section~\ref{sec:intro} summarizes the new contributions.
\IEEEcompsocthanksitem Project page: \url{https://sparkvsr.github.io/}.
\IEEEcompsocthanksitem This work has been submitted to the IEEE for possible publication. Copyright may be transferred without notice, after which this version may no longer be accessible.}}
\markboth{}{}

\IEEEtitleabstractindextext{%
\begin{abstract}
Diffusion-based video super-resolution (VSR) produces perceptually convincing results, yet users have little control over how this ill-posed problem is resolved. Our preliminary work, \textbf{SparkVSR}, allows users to restore or edit a few keyframes with any image model and propagates their content through the video using a keyframe-conditioned diffusion transformer. \textbf{SparkVSR++} extends it along three axes: \emph{interactivity}, \emph{automation} and \emph{efficiency}. \textbf{SparkVSR-Pro} combines a longer pixel-space training window with a flow-warping objective to extend anchor propagation and improve the perception--distortion trade-off. \textbf{SparkVSR-Agent} automates keyframe curation through a Planning--Execution--Reflection loop. A multimodal large language model selects keyframes, inconsistent anchors are regenerated, and a critic calibrated on human ratings guides additional anchor placement in under-restored shots. At equal anchor budgets, its planner outperforms uniform and random placement in perceptual quality on two new multi-shot datasets. \textbf{SparkVSR-Flash} addresses the autoencoder bottleneck through distillation, achieving 26.3 frames per second for reference-free VSR at 1K on a single H200, a 7.9-fold speedup over SparkVSR-Pro. Across five benchmarks, SparkVSR-Pro in reference mode achieves state-of-the-art perceptual quality and competitive temporal consistency.
\end{abstract}

}

\maketitle
\IEEEdisplaynontitleabstractindextext

\IEEEraisesectionheading{\section{Introduction}\label{sec:intro}}

\begin{figure*}[!t]
  \centering
  \includegraphics[width=\textwidth]{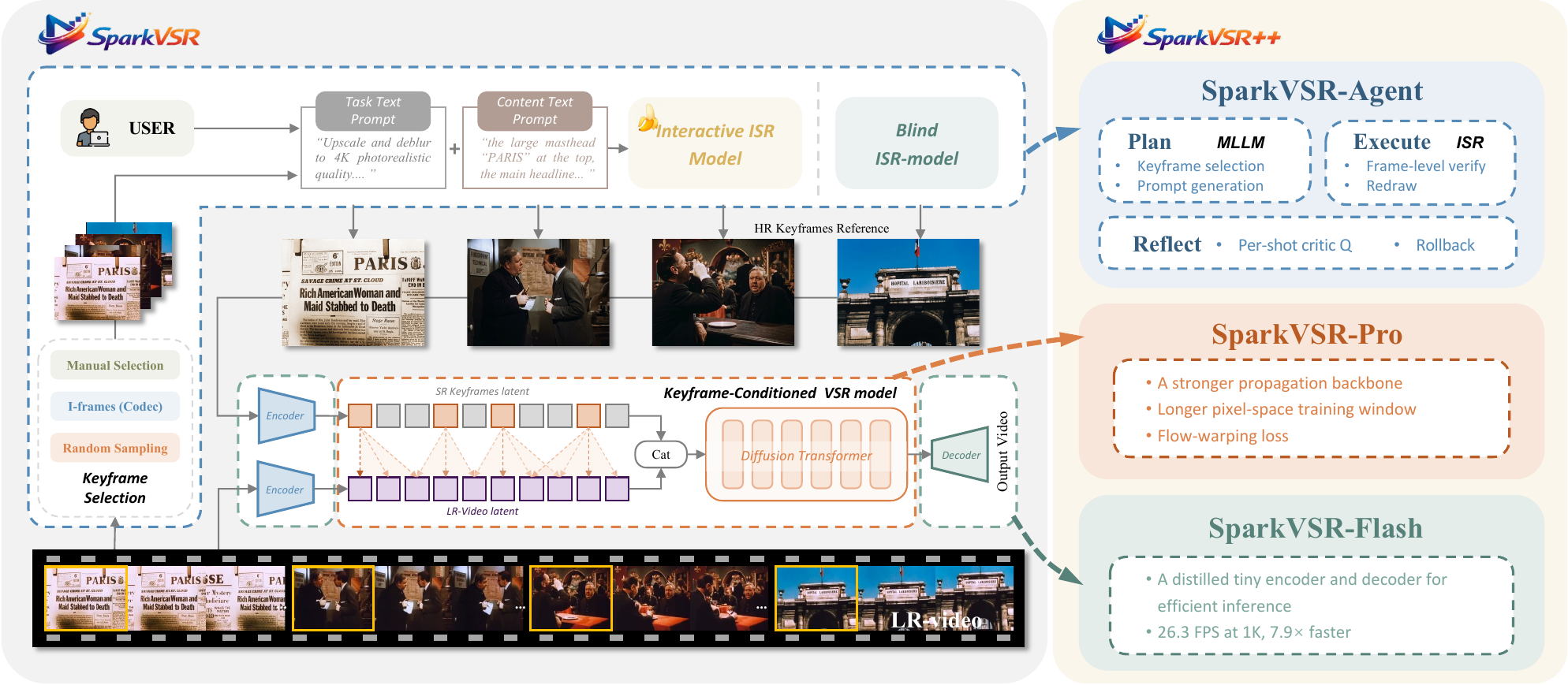}
  \caption{\textbf{SparkVSR++.} Left, SparkVSR~\cite{yu2026sparkvsr} restores selected frames with an image model and propagates them through the LR video. Right, SparkVSR-Agent selects and verifies anchors, SparkVSR-Pro extends their temporal reach, and SparkVSR-Flash accelerates propagation with a distilled VAE. Speedup is measured against Pro in reference-free mode on one H200 (Table~\ref{tab:efficiency}).}
  \label{fig:inference_pipeline}
\end{figure*}

\IEEEPARstart{V}{ideo} Super-Resolution (VSR) plays a critical role in modern computational photography and video production, aiming to restore visually pleasing, high-frequency details from degraded, low-resolution (LR) video sequences~\cite{jo2018deep, nah2019ntire}. Despite rapid progress in learning-based VSR models and impressive gains in benchmark metrics~\cite{chen2025dove, wang2025seedvr, wang2025seedvr2, zhuang2025flashvsr, tu2021ugc, tu2021rapique}, most of these approaches still operate as black boxes: once trained, they leave users little ability to steer the result. Recent attempts~\cite{xie2025star} to add control through text prompts offer only coarse, high-level guidance and fall short when precise, frame-level control is needed, which limits the usability of VSR in real restoration and content-creation workflows where subjective preference and targeted corrections are indispensable.

A central reason why controllability is difficult---but necessary---is that super-resolution is inherently ill-posed~\cite{jo2021tackling}. The same LR input can correspond to multiple plausible high-resolution (HR) reconstructions that differ in texture, sharpness, and fine appearance, and choosing among these plausible outputs is more of a user-intention problem than a learning problem. This motivates a control interface that is both expressive and lightweight.
In video workflows, keyframes are an effective interface: editing or validating a few anchor frames is far more practical than supervising every frame, yet those anchors can strongly constrain the result if the model propagates them reliably.

In parallel, single-image super-resolution (ISR)~\cite{wang2024exploiting, lin2024diffbir, wu2024one, sun2025pixel, qi2024spire, zhang2024prior} (or generic editing~\cite{zuo2025nano}) has advanced dramatically, synthesizing photorealistic textures and details with strong generative priors. Applied independently to each frame, however, it causes severe temporal inconsistency and flicker. Conversely, VSR models often lag behind the best ISR models in per-frame quality, because they must learn spatial priors and temporal consistency simultaneously. This suggests a principled decomposition: a state-of-the-art ISR model produces high-quality keyframe anchors, and a dedicated VSR model propagates them across time while staying faithful to the LR motion.

\begin{figure*}[!t]
  \centering
  \includegraphics[width=\textwidth]{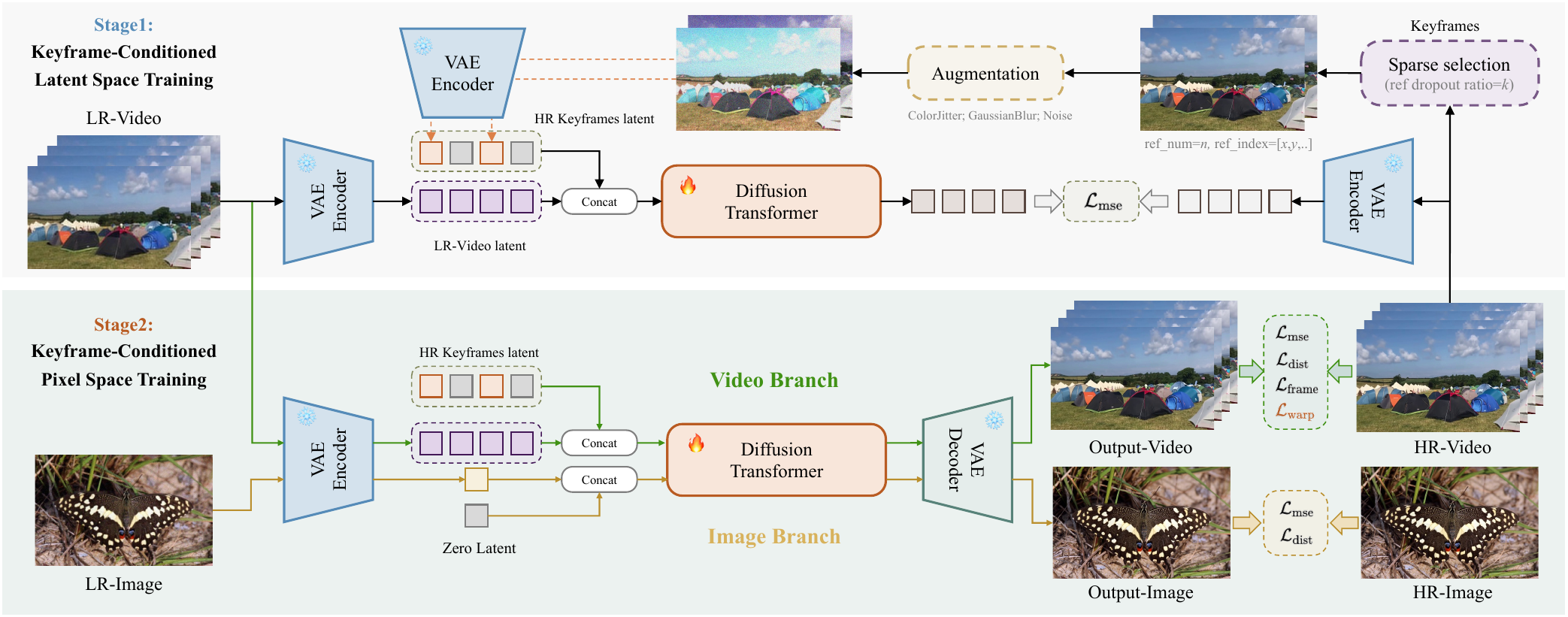}
  \caption{\textbf{Two-stage training.} \textbf{Stage~1} (latent space): sparse HR keyframes, with reference dropout, are encoded and concatenated with the LR video latents, and the DiT is trained with $\mathcal{L}_{mse}$. \textbf{Stage~2} (pixel space): the video branch is supervised by $\mathcal{L}_{mse}+\mathcal{L}_{dist}+\mathcal{L}_{frame}+\mathcal{L}_{warp}$ ($\mathcal{L}_{warp}$ is new in \textbf{SparkVSR-Pro}) and the image branch (zero latent) by $\mathcal{L}_{mse}+\mathcal{L}_{dist}$. Snowflake\,=\,frozen, flame\,=\,trained.}
  \label{fig:training_pipeline}
\end{figure*}

Based on these observations, we proposed \textbf{SparkVSR}, a controllable framework for VSR via keyframe selection and propagation (Fig.~\ref{fig:inference_pipeline}, left): a few keyframes are restored or edited with any off-the-shelf image model, from ISR networks to general-purpose editors, and a keyframe-conditioned diffusion transformer (DiT), trained with a latent--pixel two-stage scheme (Fig.~\ref{fig:training_pipeline}), propagates them through the LR video. Reference dropout lets the same model also restore without references, and reference-free guidance, inspired by classifier-free guidance~\cite{ho2022classifier}, adjusts the condition strength at inference.

The conference model leaves three questions open.
\textbf{(a) How far does the control extend, and what happens when an anchor is wrong?} Showing that a keyframe improves a metric says nothing about how many frames its effect reaches, whether the propagated signal is content-level or merely a texture exemplar, whether the framework is tied to one anchor generator, or how a hallucinated anchor behaves once it is propagated.
\textbf{(b) Who picks the keyframes, and who notices when a choice fails?} Manual selection does not scale, and a fixed sampling heuristic can miss an entire shot; in either case nothing in the system detects that a shot was left under-restored.
\textbf{(c) How fast can the VSR model run?} Once the diffusion backbone is reduced to a single forward pass, the 3D variational autoencoder (VAE)---not the transformer---dominates the wall-clock time of the VSR model: we measure $89\%/78\%/65\%$ of it at 1K/2K/4K. Accelerating the backbone further would save at most $11\%$ of the runtime at 1K; the autoencoder is the new Amdahl limit.

Our contributions span the original interactive framework, SparkVSR~\cite{yu2026sparkvsr}, and its three extensions in \textbf{SparkVSR++}. SparkVSR-Pro provides the propagation backbone for both SparkVSR-Agent and SparkVSR-Flash.

\begin{itemize}
    \item \textbf{An interactive VSR paradigm} \emph{(conference)}. We formulate VSR as an interactive reconstruction process in which sparse, editable keyframes act as controllable anchors, enabling fine-grained correction and customization beyond black-box inference.

    \item \textbf{Keyframe-conditioned latent--pixel training with reference-free guidance} \emph{(conference; extended here)}. A two-stage scheme fuses LR latents with sparse HR keyframe latents and refines them in pixel space, and reference-free guidance lets one model serve referenced and reference-free restoration. We further show that this interface separates \emph{what} is propagated from \emph{how strongly} it is followed.

    \item \textbf{SparkVSR-Pro: a stronger propagation backbone} \emph{(new)}. Keeping the conditioning design fixed, we extend the pixel-space training window, encode clips jointly and introduce a flow-warping objective. The resulting \textbf{SparkVSR-Pro} extends the temporal reach of anchors, reduces inter-frame warping error in most settings, and, with a reference, improves perceptual quality over SparkVSR at comparable or better fidelity.

    \item \textbf{SparkVSR-Agent: autonomous keyframe curation} \emph{(new)}. A Planning--Execution--Reflection loop selects, verifies, and re-anchors keyframes at two granularities---frame-level verify-and-redraw and shot-level assess-and-rollback---making keyframe-guided VSR self-correcting. At the same anchor budget it outperforms uniform and random placement in perceptual quality, and on MovieLQ-MS, with rollback, it reaches the NIQE and DOVER of uniform placement with $17$ anchors per clip while retaining $39\%$ fewer anchors.

    \item \textbf{SparkVSR-Flash: efficient, deployable inference} \emph{(new)}. We distill the video VAE, which takes $89\%$ of the single-step runtime at 1K, into a tiny autoencoder and fine-tune the diffusion transformer to its latent space, reaching $26.3$ frames per second (FPS) at 1K, a $7.9\times$ end-to-end speedup of the VSR model; Sec.~\ref{sec:efficiency} quantifies its quality trade-off.
\end{itemize}

\vspace{1mm}
\noindent\textbf{Relation to the conference version.} SparkVSR~\cite{yu2026sparkvsr} introduced the interactive interface, two-stage training and RFG. In addition to the three extensions above, we study edit propagation and failure containment, introduce MovieLQ-MS and UGC-MS, and re-evaluate the baselines with two temporal metrics and controlled comparisons using the same image prior or anchor.

\section{Related Work}

\subsection{Video Super-Resolution}
Early VSR models aggregate temporal information implicitly~\cite{jo2018deep, nah2019ntire, isobe2020video, li2020mucan} or align frames using optical flow and deformable convolutions~\cite{wang2019edvr, tian2020tdan, chan2021basicvsr, chan2022basicvsr++}. Transformers~\cite{liang2024vrt, liu2022video, liang2022recurrent} and diffusion models~\cite{ho2022video, yang2023diffusion, xie2025star, chen2025dove, wang2025seedvr, wang2025seedvr2, zhuang2025flashvsr} recover fine textures under complex degradations, but even text-guided VSR~\cite{xie2025star} offers limited control over specific local artifacts.

\subsection{Controllable Image Super-Resolution}
Diffusion priors~\cite{saharia2022palette, rombach2022high, ramesh2022hierarchical, wang2024exploiting, lin2024diffbir, wu2024one, sun2025pixel, qi2024spire, zuo2025kagent} can restore detail obscured by motion blur~\cite{zhang2021learning}. Interactive editors~\cite{google2025nanobananapro, zuo2025nano} and text or spatial conditioning~\cite{brooks2023instructpix2pix, zhang2023adding, mou2024t2i} let users specify that detail. Independent frame restoration introduces flicker~\cite{lai2018learning}. DiffIR2VR-Zero~\cite{yeh2024diffir2vr} mitigates flicker by warping latents and merging tokens while running ISR on every frame. Section~\ref{sec:comparisons} compares this approach with sparse propagation under the same prior.

\subsection{Keyframe-Conditioned Video Processing}
Video generation and editing propagate sparse visual cues~\cite{wu2023tune, geyer2023tokenflow, qi2023fatezero, liu2025generative, huang2026ffp, liu2025dreamontage, gao2026pisco, wu2026consid, gao2026visualchronometer} across local chunks~\cite{blattmann2023align}. In VSR, hallucinated motion can violate the input structure~\cite{blattmann2023stable, zhou2022magicvideo}. SparkVSR~\cite{yu2026sparkvsr} retains the LR latents to constrain motion. Earlier VSR systems obtain HR references through mixed-resolution coding~\cite{brandi2008super, hung2012video}, hybrid cameras~\cite{gupta2009enhancing} or a second smartphone camera~\cite{lee2022reference}. Our references come from restoring or editing selected frames of the LR input itself.

\subsection{Efficient Video Diffusion and Tiny Autoencoders}
The practical deployment of diffusion-based video models is bottlenecked by two costs: the iterative denoising of a large backbone, and the encode/decode passes of a heavyweight 3D VAE. A large body of work reduces the former through step distillation and one-step generation~\cite{song2023consistency, yin2024one, chen2025dove}, sparse or windowed attention~\cite{zhuang2025flashvsr}, and system-level parallelism. However, once the backbone is reduced to a single forward pass---as in one-step VSR---the VAE dominates wall-clock time, since its convolutions run at full pixel resolution. Recent efforts therefore compress the autoencoder itself via lightweight or tiny decoders~\cite{bohan2023taesd} and temporally aware variants for video~\cite{bohan2024taehv}. We distill such a tiny autoencoder for the restoration pipeline with temporal distillation losses (Sec.~\ref{sec:tinyvae}).

\subsection{Agentic and In-the-Loop Low-Level Vision}
Large language models (LLMs) and multimodal LLMs (MLLMs) are increasingly used as controllers that reason, call tools and refine their own outputs~\cite{yao2023react, shinn2023reflexion, shen2023hugginggpt, gupta2023visual}, including in image generation and editing~\cite{wang2024genartist, yang2024idea2img}. In image restoration, such agents perceive the degradations of an input and schedule a sequence of expert models~\cite{chen2024restoreagent, jiang2025multi, lin2025jarvisir, zhou2025qagent}, some reflecting on intermediate results to revise or roll back a step~\cite{zhu2025intelligent, zuo2025kagent}, and recent systems extend this tool scheduling to video~\cite{liu2025moa, zhang2026vqjarvis}. These agents decide \emph{which operators} to apply. In keyframe-guided restoration, the decision is instead \emph{where} to place the control signal: which frames to anchor, whether each anchor is faithful to its LR frame, and whether its propagation has restored the shot. Keyframe selection has been studied for video understanding~\cite{tang2025adaptive}, but, to our knowledge, not for restoration. SparkVSR-Agent makes these three decisions in a Planning--Execution--Reflection loop, turning a static selection heuristic into a self-correcting one.

\section{Methodology}

We first describe how SparkVSR-Pro propagates sparse anchors and controls their influence. SparkVSR-Agent automates anchor selection and correction, while SparkVSR-Flash accelerates the same propagation model.

\subsection{Overall Architecture}
\label{sec:architecture}
SparkVSR-Pro builds on the pretrained CogVideoX1.5-5B image-to-video (I2V) model~\cite{yang2025cogvideox} and encodes the LR video and the sparse keyframes in two separate branches (Fig.~\ref{fig:inference_pipeline}).

\vspace{1mm}
\noindent\textbf{Dual encoding.} The LR video $x_{lr} \in \mathbb{R}^{T \times H \times W \times 3}$ is encoded by the 3D causal VAE of the pretrained model, which compresses time by $4$ ($T=4k+1$ frames into $T'=k+1$ latent frames), into a 16-channel latent $Z_{lr} \in \mathbb{R}^{T' \times 16 \times H' \times W'}$. The HR references $X_{ref}$ of the selected keyframes can come from any image model, from ISR networks to general-purpose image editors; we use Nano-Banana-Pro~\cite{google2025nanobananapro, zuo2025nano} for interactive and PiSA-SR~\cite{sun2025pixel} for blind restoration. Each reference is encoded and placed at the latent index of its keyframe; with $\mathcal{K}$ the set of these indices, the reference latent at index $i \in \{1, \dots, T'\}$ is
\begin{equation}
Z_{ref}^{(i)} = 
\begin{cases} 
\mathcal{E}_{sparse}(X_{ref}^{(i)}) & \text{if } i \in \mathcal{K}, \\ 
\mathbf{0} & \text{otherwise}, 
\end{cases}
\end{equation}
where $\mathcal{E}_{sparse}$ is the spatial encoder and $\mathbf{0}$ a zero tensor, so that $Z_{ref}$ has the same shape as $Z_{lr}$.

\vspace{1mm}
\noindent\textbf{Fusion and one-step denoising.} The two latents are concatenated along channels, $Z_{in} = \text{Concat}(Z_{lr}, Z_{ref}) \in \mathbb{R}^{T' \times 32 \times H' \times W'}$, and condition the diffusion transformer $v_{\theta}$. Following DOVE~\cite{chen2025dove}, denoising starts from $Z_{lr}$ as the noisy latent at timestep $t=399$ and takes a single step: the intermediate timestep keeps the global structure of the LR video while $v_{\theta}$ synthesizes high-frequency detail. The VAE decoder $\mathcal{D}$ maps the result $Z_{sr}$ to the HR video $x_{sr} = \mathcal{D}(Z_{sr})$.

\subsection{Keyframe-Conditioned Latent--Pixel Training}
\label{sec:training}
Following the two-stage paradigm of DOVE~\cite{chen2025dove}, the model is trained first in latent space and then in pixel space (Fig.~\ref{fig:training_pipeline}).

\vspace{1mm}
\noindent\textbf{Stage~1 (latent space).} With the VAE frozen, $v_{\theta}$ is trained in latent space for efficiency, with an MSE loss between the predicted latent $Z_{sr}$ and the latent $Z_{hr}$ of the ground truth $x_{hr}$. Keyframes are sampled from $x_{hr}$ at random: their number is at most $T/4$, any two are more than $4$ frames apart (the temporal downsampling rate), and they are degraded by color jitter, Gaussian blur and noise to mimic ISR outputs. With probability $p_{drop}$ the reference latent is replaced by zeros (reference dropout), so that the same model also performs reference-free restoration.

\vspace{1mm}
\noindent\textbf{Stage~2 (pixel space).} Pixel-space losses are needed to suppress flicker and refine textures, so Stage~2 decodes the output and trains jointly on videos and images. The \textbf{video branch} samples keyframes as in Stage~1 and supervises the decoded output $\hat{x}_{sr}$ with MSE ($\mathcal{L}_{mse}$), the perceptual DISTS loss~\cite{ding2022image} ($\mathcal{L}_{dist}$), a frame-difference loss ($\mathcal{L}_{frame}$) and, new in \textbf{SparkVSR-Pro}, a flow-warping loss ($\mathcal{L}_{warp}$):
\begin{equation}
\begin{split}
\mathcal{L}_{\text{s2-video}} = \; & \mathcal{L}_{mse}(\hat{x}_{sr}, x_{hr})
 + \lambda_{1}\mathcal{L}_{dist}(\hat{x}_{sr}, x_{hr}) \\
 & + \lambda_{2}\mathcal{L}_{frame}(\hat{x}_{sr}, x_{hr})
 + \lambda_{3}\mathcal{L}_{warp}(\hat{x}_{sr}).
\end{split}
\label{eq:stage2}
\end{equation}
The flow-warping term penalizes motion-inconsistent drift between adjacent frames. Let $w_{t\rightarrow t+1}(\cdot)$ denote backward warping by the optical flow of the LR sequence and $M_{t}$ a mask excluding occluded and out-of-view pixels; then
\begin{equation}
\mathcal{L}_{warp} = \frac{1}{T-1}\sum_{t=1}^{T-1} \big\| M_{t}\odot\big(\hat{x}_{sr}^{(t+1)} - w_{t\rightarrow t+1}(\hat{x}_{sr}^{(t)})\big)\big\|_{1}.
\end{equation}
Computing flow from the LR input fixes the alignment field. Reconstruction and perceptual losses discourage overly smooth solutions that can also yield low warping error. Together with the longer Stage-2 window (Sec.~\ref{sec:implementation}), this loss distinguishes SparkVSR-Pro from the conference model SparkVSR~\cite{yu2026sparkvsr}; both are ablated in Sec.~\ref{sec:ablation}. The \textbf{image branch} concatenates a single LR image latent with a zero latent, which keeps the 32-channel input and reinforces reference-free restoration; it uses only $\mathcal{L}_{mse}$ and $\mathcal{L}_{dist}$.

\begin{figure*}[!t]
  \centering
  \includegraphics[width=\textwidth]{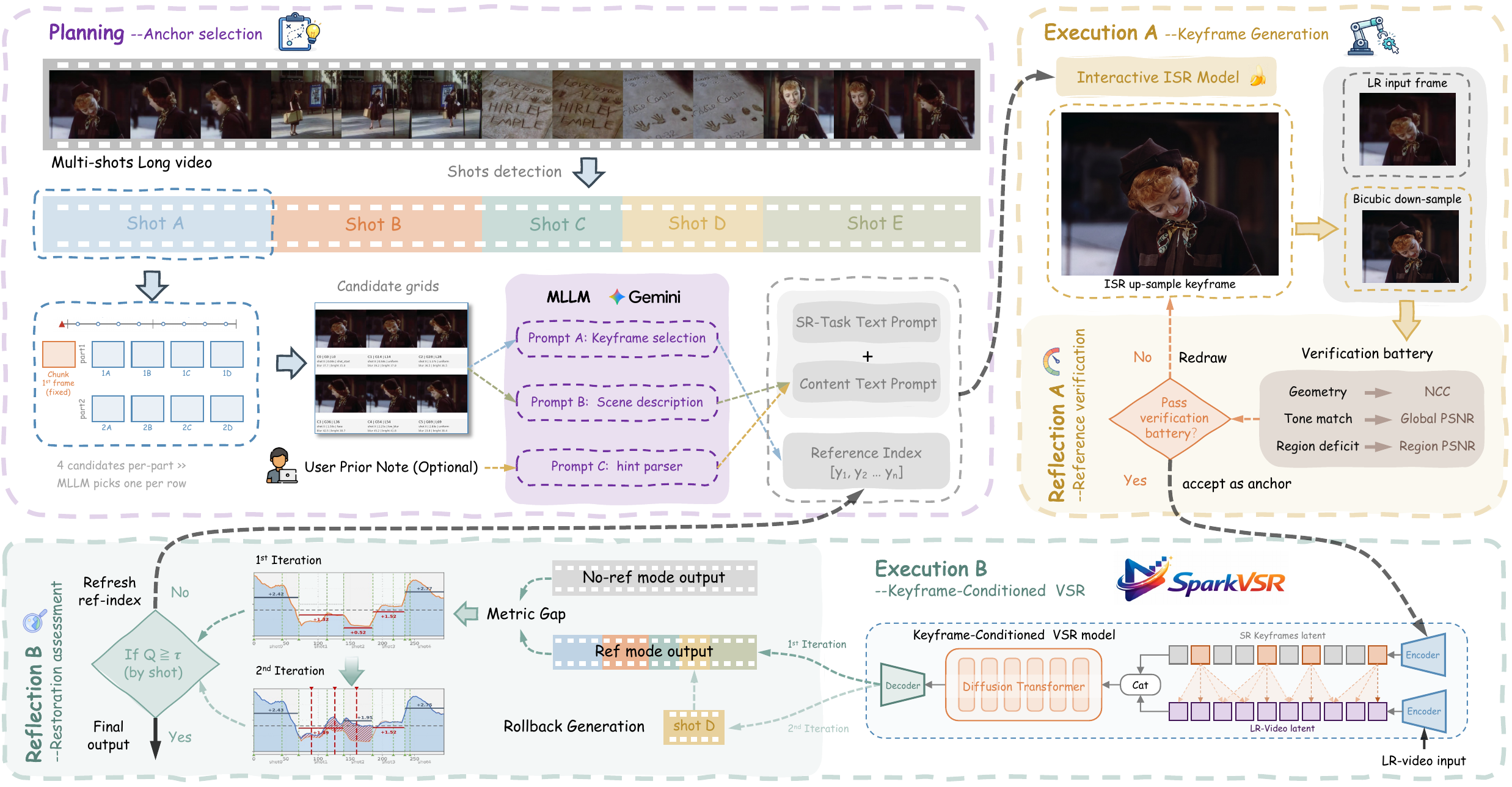}
  \caption{\textbf{Agentic keyframe curation} as a Planning--Execution--Reflection loop at two granularities. \textbf{Planning}: shot detection, a budget of one anchor per $33$ frames, MLLM anchor selection from per-shot candidate grids, and the restoration prompt. \textbf{A}: the ISR model generates each HR keyframe, and a verification battery accepts or redraws it. \textbf{B}: the VSR model propagates the anchors, and a per-shot NIQE+DOVER critic triggers \emph{rollback} on under-restored shots.}
  \label{fig:agent_pipeline}
\end{figure*}

\subsection{Flexible Interactive Inference}
\label{sec:inference}
Users can select frames manually, at random, or from codec I-frames, or delegate selection to the agent (Sec.~\ref{sec:agent}). For interactive ISR, a task prompt specifies the operation, such as deblurring, and an optional content prompt specifies details to recover, such as the masthead in Fig.~\ref{fig:inference_pipeline}.

\vspace{1mm}
\noindent\textbf{Reference-free guidance (RFG).} Reference dropout (Sec.~\ref{sec:training}) trains a single network to predict both with keyframes, from $Z_{in}$, and without, from $Z_{in}^{\varnothing} = \text{Concat}(Z_{lr}, \mathbf{0})$. As in classifier-free guidance~\cite{ho2022classifier}, the two are combined as
\begin{equation}
\hat{v} = v_{\theta}(Z_{in}^{\varnothing}) + s\,\big(v_{\theta}(Z_{in}) - v_{\theta}(Z_{in}^{\varnothing})\big),
\end{equation}
where $s \ge 0$ is the guidance scale. The difference term isolates the contribution of the keyframes to the prediction, and $s$ scales it: $s = 0$ recovers reference-free restoration, $s = 1$ the standard keyframe-conditioned prediction, $0 < s < 1$ interpolates between the two, and $s > 1$ extrapolates along the keyframe direction, transferring more of the anchors' high-frequency detail. Raising $s$ thus trades fidelity for perceptual quality along the perception--distortion trade-off (Sec.~\ref{sec:ablation}); lowering it re-grounds the output in the LR video and contains a hallucinated or inconsistent anchor rather than propagating it (Sec.~\ref{sec:controllability}).

\subsection{Agentic Keyframe Curation}
\label{sec:agent}
The controllability above assumes that a suitable set of keyframes has been chosen and that each anchor is good enough to fix its neighborhood. Both assumptions can fail on multi-shot footage. Among the strategies of Sec.~\ref{sec:inference}, \emph{manual} selection does not scale, \emph{random} sampling may leave a shot uncovered, and \emph{codec I-frames} follow the encoder rather than the content: they reduce to one anchor per shot or to uniform sampling and ignore changes within a shot, such as a turning face or text coming into view. An ISR-generated anchor, in turn, may alter the content or leave its shot under-restored. We therefore hand keyframe management to an agent organized as a \textbf{Planning--Execution--Reflection} loop at two granularities: a frame-level \emph{verify-and-redraw} around anchor generation and a shot-level \emph{assess-and-rollback} around propagation (Fig.~\ref{fig:agent_pipeline}). Within the loop, the MLLM makes the content judgment of which frames to anchor; the anchor budget, the verification and the rollback trigger are explicit rules, and the budget and the trigger are set from measurements and human preferences (Sec.~\ref{sec:agent_exp}).

\vspace{1mm}
\noindent\textbf{Planning---anchor budget and selection.} Each clip is first split into shots with PySceneDetect's content detector~\cite{castellano2024pyscenedetect}, and inference chunks are aligned to the shots so that no chunk straddles a cut. The planner then decides how many anchors to use and where to place them. \emph{How many} is fixed by measurement rather than left to the MLLM: beyond about one anchor per $33$ frames, further anchors add little spatial quality but keep increasing the temporal warping error (Sec.~\ref{sec:agent_exp}), so a clip of $n$ frames receives $B=\mathrm{round}(n/33)$ anchors, shared among its chunks in proportion to their length. The first frame of every chunk is always an anchor, which guarantees that every shot is covered. \emph{Where} the others go is decided by content: a chunk with $b$ anchors is split into $b-1$ equal parts, up to four candidates are taken evenly from each part, and all candidates of a shot are shown to an MLLM (Gemini~3 Flash~\cite{google2025gemini3flash} by default; open models work as well, Sec.~\ref{sec:agent_exp}) as one grid with a row per part. The MLLM picks one candidate per row, favoring content-rich frames (legible text, faces in close-up, structural detail) over blurred or transitional ones; if its reply is unusable, the sharpest candidate is taken. This yields the reference indices $\{y_1,\dots,y_B\}$. The planner also assembles the restoration prompt (Sec.~\ref{sec:inference}): the default \emph{Task Text Prompt}, optionally extended by a \emph{Content Text Prompt} with a scene description and, if the user gives a free-form note, hints quoted verbatim from it so that none is hallucinated.

\vspace{1mm}
\noindent\textbf{Execution~A + Reflection~A---keyframe generation with reference verification.} The interactive ISR model super-resolves each selected frame into an HR keyframe. Some of its outputs alter the content or the framing, so an anchor is accepted only if it passes a \emph{verification battery} against its LR frame $x_{lr}$:
\begin{equation}
\begin{aligned}
&|s^{\star}-1|\le 0.08,\qquad \mathrm{PSNR}(x_{lr},\tilde{r})\ge 25\,\text{dB},\\
&\max\nolimits_{k}\big(P_{g}-P_{k}\big)\le 6\,\text{dB},
\end{aligned}
\end{equation}
Here $s^\star$ maximizes normalized cross-correlation over zoom levels, $\tilde r$ is the downsampled anchor after per-channel gain and bias correction, and $P_g,P_k$ are global and regional PSNR. We also check the aspect ratio. The regional test applies only when boxes are provided and is inactive in our experiments. We accept the first passing draw or keep the highest-PSNR draw after three failures (Supplementary Sec.~S1.2).

\vspace{1mm}
\noindent\textbf{Execution~B + Reflection~B---conditioned VSR with rollback.} The accepted anchors condition the DiT (Sec.~\ref{sec:architecture}), and a reference-free run of the clip serves as a yardstick. For every shot, a critic \emph{assesses} how much the anchors helped:
\begin{equation}
Q=\frac{1}{2}\left(\frac{\Delta_{\mathrm{NIQE}}}{\sigma_{\mathrm{NIQE}}}+\frac{\Delta_{\mathrm{DOVER}}}{\sigma_{\mathrm{DOVER}}}\right),
\end{equation}
where the gains over the reference-free run are the decrease in mean frame NIQE~\cite{mittal2012making} and the increase in shot DOVER~\cite{wu2023exploring}. We normalize by their standard deviations across calibration shots. If $Q<\tau$, we add an anchor at the midpoint of the longest unanchored span (gap rule), verify it as above and rerun only the affected shot. We try a second anchor only if the first raises $Q$ but leaves it below $\tau$. We keep the version with the highest $Q$. Blind ratings determine $\tau$ for each setting (Sec.~\ref{sec:agent_setup}). Section~\ref{sec:agent_reflection} compares the gap rule with placing an anchor at the smallest frame-wise NIQE gain. Supplementary Sec.~S1.3 gives the algorithm.

\subsection{Distilled Tiny VAE for Deployable Inference}
\label{sec:tinyvae}
\begin{figure}[!t]
  \centering
  \includegraphics[width=\columnwidth]{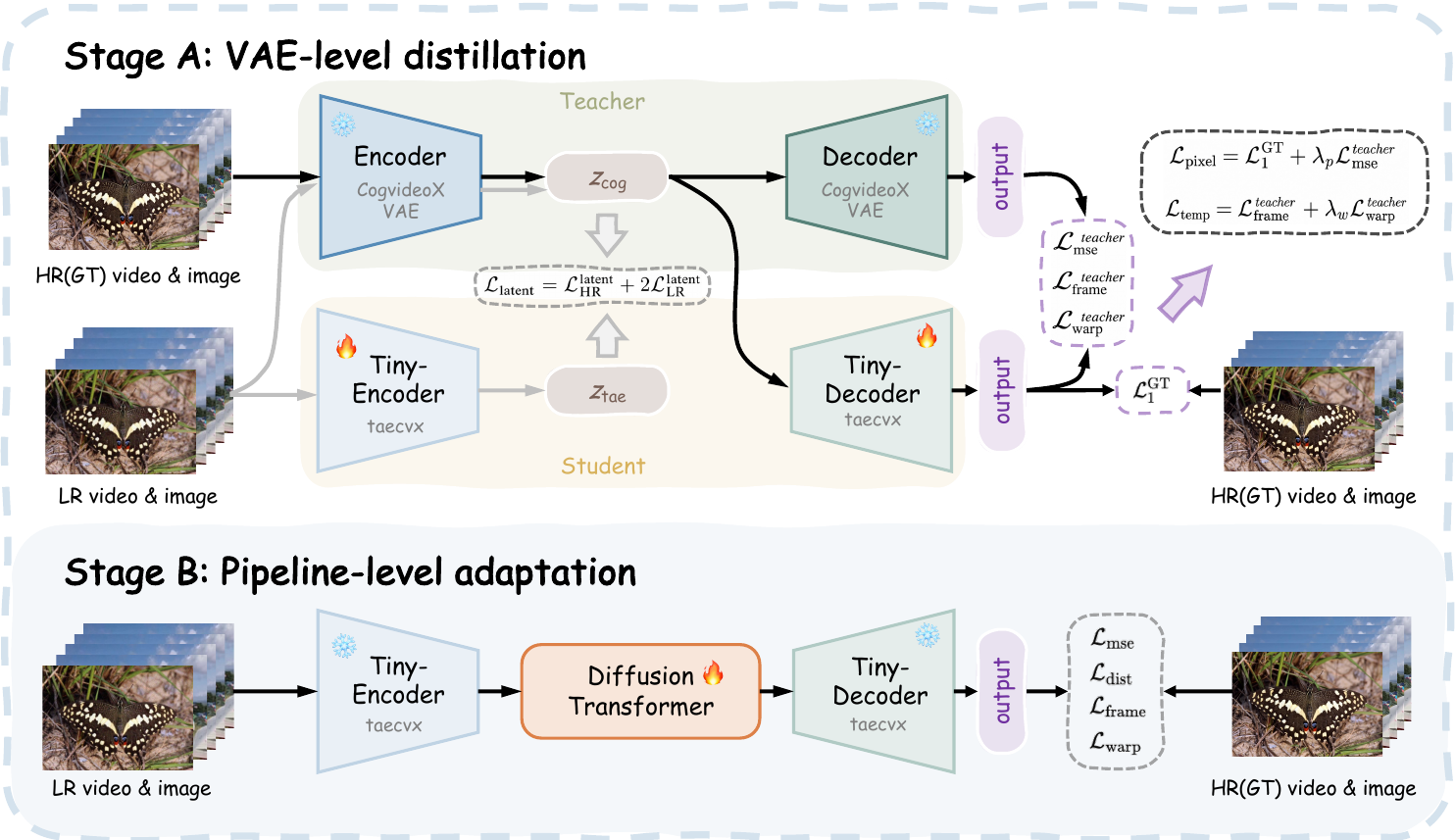}
  \caption{\textbf{Two-stage tiny-VAE distillation.} \textbf{Stage A} distills the tiny autoencoder against the frozen CogVideoX VAE (latent, pixel, and temporal losses; teacher\,=\,CogVideoX decoding the same latents). \textbf{Stage B} freezes the tiny VAE and fully fine-tunes the DiT end-to-end against the HR target. Snowflake\,=\,frozen, flame\,=\,trained.}
  \label{fig:distillation}
\end{figure}

SparkVSR-Pro restores each chunk in a single DiT pass. On one H200 (33 frames, bf16), the DiT takes only $1.07$ of $9.88$\,s at 1K. The $215.6$M-parameter CogVideoX VAE accounts for the remaining $89\%$ ($27\%$ encoding, $62\%$ decoding), and still takes $78\%$ at 2K and $65\%$ at 4K. An off-the-shelf tiny autoencoder blends neighboring frames at fixed spatial locations without motion compensation, which can blur moving objects. We therefore distill a tiny autoencoder and adapt the DiT to it in two stages (Fig.~\ref{fig:distillation}).

\vspace{1mm}
\noindent\textbf{Stage A---VAE-level distillation.} We initialize the $11.3$M-parameter student from the TAECVX checkpoint in TAEHV~\cite{bohan2024taehv,bohan2023taesd}. Its 16-channel latent layout matches that of CogVideoX. We distill both its encoder $\mathcal{E}_{tae}$ and decoder $\mathcal{D}_{tae}$ against the frozen CogVideoX VAE $(\mathcal{E}_{cog},\mathcal{D}_{cog})$ using HR and degraded LR views of images and videos. Let $z_{cog}=\mathcal{E}_{cog}(x)$ and $z_{tae}=\mathcal{E}_{tae}(x)$ be the teacher and student latents, and let $\tilde{x}=\mathcal{D}_{cog}(z_{cog})$ (teacher output) and $\hat{x}=\mathcal{D}_{tae}(z_{cog})$ (student decoding the \emph{teacher} latent) be their reconstructions. Three objectives are used.

\emph{(i) Latent alignment.} Each term $\mathcal{L}^{latent}=\mathrm{MSE}(z_{tae},z_{cog})+\big(1-\cos(z_{tae},z_{cog})\big)$ matches both magnitude and direction; the LR path is up-weighted since the DiT consumes LR latents:
\begin{equation}
\mathcal{L}_{latent}=\mathcal{L}^{latent}_{HR}+2\,\mathcal{L}^{latent}_{LR}.
\end{equation}

\emph{(ii) Pixel.} On the HR view, the student decoding of the teacher latent is matched to both the HR input $x_{hr}$ (L1) and the teacher's pixels (MSE):
\begin{equation}
\mathcal{L}_{pixel}=\mathcal{L}_{1}(\hat{x},x_{hr})+\lambda_{p}\,\mathcal{L}^{teacher}_{mse}(\hat{x},\tilde{x}).
\end{equation}

\emph{(iii) Temporal.} On the same view, a frame-difference term and the occlusion-aware flow-warping term distill the teacher's \emph{rendered} motion, both taken against $\tilde{x}$:
\begin{equation}
\mathcal{L}_{temp}=\mathcal{L}^{teacher}_{frame}(\hat{x},\tilde{x})+\lambda_{w}\,\mathcal{L}^{teacher}_{warp}(\hat{x},\tilde{x}).
\end{equation}

The total is $\mathcal{L}_{A}=\mathcal{L}_{latent}+\mathcal{L}_{pixel}+\lambda_{t}\mathcal{L}_{temp}$. Because the teacher target is always CogVideoX decoding the \emph{same} latents---how a non-smearing VAE renders them over time---the compact decoder is trained toward the teacher's motion-consistent rendering, while $\mathcal{L}_{latent}$ pulls the student latents toward those the DiT was trained on.

\vspace{1mm}
\noindent\textbf{Stage B---pipeline-level adaptation.} Because the tiny latents still differ from those the DiT was trained on, swapping the VAE entails re-tuning the DiT. We therefore \emph{freeze the entire tiny autoencoder} at its Stage-A optimum and \emph{fully fine-tune the diffusion transformer} $v_{\theta}$, initialized from SparkVSR-Pro, through the real single-step VSR pipeline,
\begin{equation}
\hat{y}=\mathcal{D}_{tae}\big(v_{\theta}(\mathcal{E}_{tae}(x_{lr}),Z_{ref})\big),\qquad\text{only } v_{\theta}\text{ trainable},
\end{equation}
and supervise the output with the Stage-2 losses of Sec.~\ref{sec:training}, against the HR ground truth $x_{hr}$ and the LR flow rather than a teacher:
\begin{equation}
\mathcal{L}_{B}=\mathcal{L}_{mse}+\lambda_{1}\mathcal{L}_{dist}+\lambda_{2}\mathcal{L}_{frame}+\lambda_{3}\mathcal{L}_{warp},
\end{equation}
with the weights of Eq.~\eqref{eq:stage2}. Stage~B thus adapts the DiT to the fixed tiny latent space instead of retraining the decoder. We refer to the resulting efficient model as \textbf{SparkVSR-Flash}, and analyze its speedups and quality trade-off in Sec.~\ref{sec:efficiency}.

\section{Experiments}

\subsection{Experimental Settings}
\label{sec:implementation}

\vspace{1mm}
\noindent \textbf{Datasets.} Following the training data configuration of DOVE~\cite{chen2025dove}, our training corpus combines 2,055 high-resolution video clips from HQ-VSR (degraded via RealBasicVSR~\cite{chan2022investigating}) and 900 images from DIV2K~\cite{agustsson2017ntire} (degraded via Real-ESRGAN~\cite{wang2021real}). For evaluation, we employ synthetic benchmarks (UDM10~\cite{yi2019progressive}, SPMCS~\cite{tao2017detail}, YouHQ40~\cite{zhou2024upscale}) with training-matched degradations, alongside real-world datasets like RealVSR~\cite{yang2021real}, which contains smartphone-captured LR--HR pairs.
We also evaluate on \textbf{MovieLQ}~\cite{yu2026sparkvsr}, our dataset of ten 360p ($480\times 360$) vintage film clips, five each from \emph{The Man on the Eiffel Tower} (1949) and \emph{Summertime} (1955), that cover diverse scenes, including text, human subjects, and landscapes. Each clip has 192 frames (8 seconds at $23.976$ frames per second). Unlike existing benchmarks, it offers longer sequences with complex, authentic degradations inherently originating from historical imaging devices and legacy video compression. The clips from the public-domain \emph{The Man on the Eiffel Tower} are released as frames, and those from \emph{Summertime} as timecodes with the scripts that rebuild them.

\vspace{1mm}
\noindent \textbf{Evaluation metrics.} We report the full-reference metrics PSNR, SSIM~\cite{wang2004image} and LPIPS~\cite{zhang2018unreasonable}, the no-reference image quality metrics CLIP-IQA~\cite{wang2023exploring} and MUSIQ~\cite{ke2021musiq}, and the video quality metrics FasterVQA~\cite{wu2023neighbourhood} and DOVER~\cite{wu2023exploring}; the agentic-curation analysis (Sec.~\ref{sec:agent_exp}) additionally reports NIQE~\cite{mittal2012making}. Temporal consistency is measured by two metrics. The warping error $E_{warp}$ is the mean squared difference between consecutive output frames after aligning them with RAFT~\cite{teed2020raft} optical flow (pixel values in $[0,1]$) and needs no ground truth. tLPIPS~\cite{chu2020learning}, $|\mathrm{LPIPS}(o_t,o_{t+1})-\mathrm{LPIPS}(g_t,g_{t+1})|$, compares the change between consecutive output frames $o$ with that of the ground truth $g$, so it penalizes both flicker and over-smoothed, overly static output.

\vspace{1mm}
\noindent \textbf{Implementation details.} SparkVSR-Pro, like the conference model, is built upon the CogVideoX1.5-5B I2V~\cite{yang2025cogvideox} foundation model and optimized via a two-stage fine-tuning strategy on four NVIDIA H200 GPUs (total batch size 8) using the AdamW optimizer~\cite{loshchilov2018fixing} ($\beta_1=0.9$, $\beta_2=0.95$). The reference-dropout probability is $p_{drop}=0.1$. Stage~1 is trained on video sequences only ($640\times 320$ resolution, 33 frames) for 10,000 iterations at a learning rate of $2\times 10^{-5}$. Stage~2 is trained on videos and images in equal proportion; for the backbone \textbf{SparkVSR-Pro}, it uses a $17$-frame temporal window and the warping objective $\mathcal{L}_{warp}$, with $\lambda_1=\lambda_2=1$ and $\lambda_3=0.5$, for 500 iterations at $5\times 10^{-6}$. The conference SparkVSR~\cite{yu2026sparkvsr} follows the same Stage-2 schedule but with a $2$-frame window, per-frame VAE encoding and no $\mathcal{L}_{warp}$. The training settings of \textbf{SparkVSR-Flash} (Sec.~\ref{sec:tinyvae}) are given in Supplementary Sec.~S2. Efficiency is benchmarked on a single NVIDIA H200 GPU (Sec.~\ref{sec:efficiency}).

\begin{table*}[!t]
    \centering
    \footnotesize
    \renewcommand{\arraystretch}{1.2}
    \setlength{\tabcolsep}{3pt}
    \caption{Comparison with state-of-the-art methods in the reference-free (ref-free) and PiSA-SR reference (PiSA) modes. SparkVSR: conference model~\cite{yu2026sparkvsr}; SparkVSR-Pro: backbone of this paper. Table~\ref{tab:main_pisa} reports Nano-Banana-Pro results. Temporal metrics: $E_{warp}\times10^{3}$ and tLPIPS${}\times10^{2}$; MovieLQ has no ground truth, so only $E_{warp}$ is reported. Dark and light green mark the best and second best per row.}
    \vspace{-8pt}
    \label{tab:main_results_final}

    \resizebox{\textwidth}{!}{%
    \begin{tabular}{c | c | C C C C C C | C C C C}
        \Xhline{1pt}
        \multirow{2}{*}{\scriptsize Dataset} & \multirow{2}{*}{\scriptsize Metric} &
        \multicolumn{6}{c|}{\scriptsize Baselines (reference-free)} &
        \multicolumn{2}{c}{\scriptsize SparkVSR~\cite{yu2026sparkvsr}} &
        \multicolumn{2}{c}{\scriptsize SparkVSR-Pro} \\
        \cline{3-8}\cline{9-10}\cline{11-12}
        & & \scriptsize STAR & \scriptsize DOVE & \scriptsize \makecell{SeedVR2\\3B} & \scriptsize \makecell{SeedVR2\\7B} &
        \scriptsize \makecell{FlashVSR\\Tiny} & \scriptsize \makecell{FlashVSR\\Full} &
        \scriptsize ref-free & \scriptsize PiSA & \scriptsize ref-free & \scriptsize PiSA \\
        \hline
        \multirow{9}{*}{UDM10}
        & PSNR$\uparrow$     & 24.11 & \msbest{26.52} & 25.29 & 25.44 & 23.84 & 23.58 & \mbest{26.62} & 23.43 & 26.20 & 23.90 \\
        & SSIM$\uparrow$     & 0.7052 & \msbest{0.7697} & 0.7573 & 0.7583 & 0.7095 & 0.6993 & \mbest{0.7756} & 0.6710 & 0.7664 & 0.6751 \\
        & LPIPS$\downarrow$  & 0.3987 & 0.2709 & 0.2667 & \mbest{0.2526} & 0.2800 & 0.2915 & 0.2830 & 0.3548 & \msbest{0.2605} & 0.3346 \\
        & MUSIQ$\uparrow$    & 35.58 & 61.11 & 47.13 & 49.06 & 63.42 & 65.84 & 55.79 & \msbest{67.52} & 57.99 & \mbest{68.45} \\
        & CLIP-IQA$\uparrow$ & 0.2505 & 0.5011 & 0.2797 & 0.2882 & 0.4587 & 0.5016 & 0.4303 & \msbest{0.6252} & 0.4733 & \mbest{0.6525} \\
        & FasterVQA$\uparrow$& 0.6046 & 0.8155 & 0.5894 & 0.6256 & 0.7707 & 0.7899 & 0.7535 & \msbest{0.8202} & 0.7846 & \mbest{0.8371} \\
        & DOVER$\uparrow$    & 0.3331 & 0.5664 & 0.3716 & 0.4095 & 0.5178 & 0.5317 & 0.5494 & \msbest{0.6411} & 0.5572 & \mbest{0.6513} \\
        & $E_{warp}\downarrow$ & \mbest{1.29} & 1.80 & 1.86 & 1.79 & 1.99 & 2.04 & 1.75 & 2.30 & \msbest{1.69} & 2.15 \\
        & tLPIPS$\downarrow$ & 2.49 & 1.72 & 1.69 & 1.98 & 1.87 & 1.78 & 1.82 & \mbest{1.54} & 1.82 & \msbest{1.58} \\
        \hline
        \multirow{9}{*}{SPMCS}
        & PSNR$\uparrow$     & 21.23 & \mbest{23.08} & 22.20 & 22.51 & 21.51 & 21.39 & \msbest{23.04} & 20.12 & 22.95 & 20.99 \\
        & SSIM$\uparrow$     & 0.5364 & \msbest{0.6190} & 0.6067 & 0.6183 & 0.5463 & 0.5403 & \mbest{0.6237} & 0.4908 & 0.6185 & 0.5044 \\
        & LPIPS$\downarrow$  & 0.5469 & 0.2887 & 0.2888 & \mbest{0.2782} & 0.2907 & 0.3015 & 0.3139 & 0.3387 & \msbest{0.2813} & 0.3237 \\
        & MUSIQ$\uparrow$    & 34.96 & 69.11 & 63.73 & 64.06 & 68.20 & 69.48 & 65.53 & \msbest{73.38} & 66.23 & \mbest{73.57} \\
        & CLIP-IQA$\uparrow$ & 0.2595 & 0.5708 & 0.4288 & 0.4314 & 0.4441 & 0.4738 & 0.4937 & \mbest{0.6811} & 0.5552 & \msbest{0.6744} \\
        & FasterVQA$\uparrow$& 0.3832 & 0.7227 & 0.6810 & 0.6911 & 0.7291 & 0.7306 & 0.6791 & 0.7105 & \msbest{0.7382} & \mbest{0.7436} \\
        & DOVER$\uparrow$    & 0.2477 & 0.4858 & 0.4391 & 0.4297 & 0.4856 & 0.4701 & 0.4300 & \msbest{0.5337} & 0.4995 & \mbest{0.5471} \\
        & $E_{warp}\downarrow$ & \msbest{0.84} & 0.90 & 1.07 & 0.98 & 1.10 & 1.18 & \msbest{0.84} & 1.22 & \mbest{0.79} & 1.07 \\
        & tLPIPS$\downarrow$ & 1.47 & 0.75 & 1.05 & 0.87 & 1.19 & 1.32 & \mbest{0.61} & 0.81 & 0.68 & \msbest{0.67} \\
        \hline
        \multirow{9}{*}{YouHQ40}
        & PSNR$\uparrow$     & 22.71 & \mbest{24.44} & 23.31 & 23.38 & 22.35 & 22.09 & \msbest{24.35} & 21.75 & 24.17 & 22.22 \\
        & SSIM$\uparrow$     & 0.6379 & \mbest{0.6807} & 0.6594 & 0.6678 & 0.5998 & 0.5912 & \msbest{0.6787} & 0.5786 & 0.6747 & 0.5733 \\
        & LPIPS$\downarrow$  & 0.4558 & 0.2950 & \msbest{0.2621} & \mbest{0.2441} & 0.2835 & 0.2894 & 0.3272 & 0.3501 & 0.2836 & 0.3245 \\
        & MUSIQ$\uparrow$    & 32.32 & 61.03 & 60.80 & 63.18 & 65.97 & 68.69 & 55.41 & \msbest{69.10} & 57.94 & \mbest{70.49} \\
        & CLIP-IQA$\uparrow$ & 0.2807 & 0.4867 & 0.4106 & 0.4216 & 0.4644 & 0.5043 & 0.4269 & \msbest{0.6346} & 0.4731 & \mbest{0.6462} \\
        & FasterVQA$\uparrow$& 0.5398 & 0.8477 & 0.8554 & 0.8581 & 0.8547 & \mbest{0.8655} & 0.8075 & 0.8420 & 0.8586 & \msbest{0.8587} \\
        & DOVER$\uparrow$    & 0.4882 & 0.7020 & 0.7041 & 0.7050 & 0.6732 & 0.6783 & 0.6694 & \mbest{0.7315} & 0.7075 & \msbest{0.7277} \\
        & $E_{warp}\downarrow$ & \mbest{1.43} & 1.54 & 2.02 & 2.53 & 2.44 & 2.57 & 1.48 & 2.02 & \msbest{1.46} & 1.90 \\
        & tLPIPS$\downarrow$ & 3.56 & 1.76 & \msbest{1.36} & 1.40 & 1.61 & 1.46 & 1.87 & \msbest{1.36} & 1.72 & \mbest{1.31} \\
        \hline
        \multirow{9}{*}{RealVSR}
        & PSNR$\uparrow$     & 17.30 & \mbest{22.32} & 21.21 & \msbest{22.13} & 19.84 & 19.62 & 22.00 & 19.72 & 21.95 & 20.35 \\
        & SSIM$\uparrow$     & 0.5253 & \mbest{0.7301} & 0.7010 & 0.7189 & 0.5613 & 0.5561 & 0.7222 & 0.6183 & \msbest{0.7230} & 0.6293 \\
        & LPIPS$\downarrow$  & 0.3268 & \msbest{0.1850} & 0.2168 & 0.1998 & 0.2367 & 0.2316 & \mbest{0.1809} & 0.2165 & 0.2018 & 0.2092 \\
        & MUSIQ$\uparrow$    & 68.61 & 71.69 & 64.71 & 63.92 & 68.02 & 71.12 & 71.84 & \msbest{75.44} & 72.59 & \mbest{75.51} \\
        & CLIP-IQA$\uparrow$ & 0.3377 & 0.5207 & 0.3013 & 0.2853 & 0.3454 & 0.3927 & 0.5407 & \msbest{0.6216} & 0.5450 & \mbest{0.6238} \\
        & FasterVQA$\uparrow$& 0.7184 & 0.7929 & 0.7287 & 0.7284 & 0.7514 & 0.7501 & 0.7861 & \msbest{0.7946} & 0.7852 & \mbest{0.7998} \\
        & DOVER$\uparrow$    & 0.5672 & 0.6150 & 0.5486 & 0.5241 & 0.5278 & 0.5270 & 0.6180 & \msbest{0.6399} & 0.6270 & \mbest{0.6495} \\
        & $E_{warp}\downarrow$ & 4.31 & \mbest{2.22} & 3.01 & 2.42 & 3.20 & 3.07 & 2.35 & 3.53 & \msbest{2.30} & 3.09 \\
        & tLPIPS$\downarrow$ & 1.55 & 1.75 & 1.72 & 1.73 & 2.45 & 2.04 & 1.82 & \msbest{1.53} & 1.74 & \mbest{1.52} \\
        \hline
        \multirow{5}{*}{MovieLQ}
        & MUSIQ$\uparrow$    & 59.68 & 60.71 & 49.59 & 45.97 & 64.79 & 66.38 & 56.34 & \msbest{68.88} & 56.98 & \mbest{69.29} \\
        & CLIP-IQA$\uparrow$ & 0.3731 & 0.5433 & 0.3309 & 0.2894 & 0.5487 & 0.5754 & 0.4622 & \msbest{0.6361} & 0.5071 & \mbest{0.6818} \\
        & FasterVQA$\uparrow$& 0.7611 & 0.7647 & 0.5534 & 0.4184 & 0.7800 & 0.7822 & 0.7065 & \msbest{0.8028} & 0.6790 & \mbest{0.8110} \\
        & DOVER$\uparrow$    & 0.5696 & 0.5101 & 0.3619 & 0.3130 & 0.5485 & 0.5544 & 0.5121 & \mbest{0.6212} & 0.4824 & \msbest{0.6143} \\
        & $E_{warp}\downarrow$ & 2.02 & 1.80 & 2.05 & 1.89 & 2.19 & 2.25 & \mbest{1.67} & 2.27 & \msbest{1.75} & 2.17 \\
        \Xhline{1pt}
    \end{tabular}%
    }
\end{table*}

\begin{table}[!t]
    \centering
    \scriptsize
    \renewcommand{\arraystretch}{1.2}
    \setlength{\tabcolsep}{3pt}
    \caption{The SparkVSR family in the reference-free and Nano-Banana-Pro (NBP) reference modes: the conference \textbf{SparkVSR}~\cite{yu2026sparkvsr}, the backbone \textbf{SparkVSR-Pro} and the distilled \textbf{SparkVSR-Flash} (Sec.~\ref{sec:efficiency}). C-IQA: CLIP-IQA; F-VQA: FasterVQA. Temporal metrics as in Table~\ref{tab:main_results_final}. The \best{best} and \sbest{second best} per row are highlighted.}
    \vspace{-8pt}
    \label{tab:main_pisa}
    \begin{tabularx}{\columnwidth}{c | c | Y Y Y | Y Y Y}
        \Xhline{1pt}
        \multirow{2}{*}{Data} & \multirow{2}{*}{Metric} & \multicolumn{3}{|c}{Reference-free} & \multicolumn{3}{|c}{NBP reference} \\
        \cline{3-5}\cline{6-8}
        & & Conf. & Pro & Flash & Conf. & Pro & Flash \\
        \hline
        \multirow{9}{*}{UDM10}
        & PSNR$\uparrow$ & \best{26.62} & 26.20 & \sbest{26.26} & 23.70 & 23.79 & 24.17 \\
        & SSIM$\uparrow$ & \best{0.7756} & \sbest{0.7664} & 0.7626 & 0.6807 & 0.6691 & 0.6791 \\
        & LPIPS$\downarrow$ & 0.2830 & \sbest{0.2605} & \best{0.2566} & 0.3376 & 0.3293 & 0.3271 \\
        & MUSIQ$\uparrow$ & 55.79 & 57.99 & 55.80 & \sbest{66.16} & \best{66.79} & 63.35 \\
        & C-IQA$\uparrow$ & 0.4303 & 0.4733 & 0.4470 & \sbest{0.5501} & \best{0.5688} & 0.5182 \\
        & F-VQA$\uparrow$ & 0.7535 & 0.7846 & 0.7551 & 0.8357 & \best{0.8683} & \sbest{0.8427} \\
        & DOVER$\uparrow$ & 0.5494 & 0.5572 & 0.5215 & \sbest{0.6902} & \best{0.7290} & 0.6744 \\
        & $E_{warp}\downarrow$ & 1.75 & \sbest{1.69} & \best{1.65} & 2.09 & 1.90 & 1.95 \\
        & tLPIPS$\downarrow$ & 1.82 & 1.82 & 1.99 & \best{1.38} & \sbest{1.54} & 2.71 \\
        \hline
        \multirow{9}{*}{SPMCS}
        & PSNR$\uparrow$ & \best{23.04} & \sbest{22.95} & 22.87 & 19.68 & 20.42 & 21.04 \\
        & SSIM$\uparrow$ & \best{0.6237} & \sbest{0.6185} & 0.6130 & 0.4704 & 0.4777 & 0.4992 \\
        & LPIPS$\downarrow$ & 0.3139 & \best{0.2813} & \sbest{0.2835} & 0.3356 & 0.3210 & 0.3164 \\
        & MUSIQ$\uparrow$ & 65.53 & 66.23 & 65.18 & \sbest{72.97} & \best{73.28} & 70.35 \\
        & C-IQA$\uparrow$ & 0.4937 & 0.5552 & 0.5143 & \best{0.6830} & \sbest{0.6773} & 0.6011 \\
        & F-VQA$\uparrow$ & 0.6791 & 0.7382 & 0.7340 & 0.7474 & \sbest{0.7682} & \best{0.7698} \\
        & DOVER$\uparrow$ & 0.4300 & 0.4995 & 0.4697 & \sbest{0.5781} & \best{0.5813} & 0.5557 \\
        & $E_{warp}\downarrow$ & \sbest{0.84} & \best{0.79} & \best{0.79} & 1.38 & 1.21 & 1.21 \\
        & tLPIPS$\downarrow$ & \best{0.61} & \sbest{0.68} & 1.26 & 1.35 & 1.12 & 2.17 \\
        \hline
        \multirow{9}{*}{YouHQ40}
        & PSNR$\uparrow$ & \best{24.35} & \sbest{24.17} & 24.13 & 22.27 & 22.22 & 22.56 \\
        & SSIM$\uparrow$ & \best{0.6787} & \sbest{0.6747} & 0.6687 & 0.5990 & 0.5897 & 0.5969 \\
        & LPIPS$\downarrow$ & 0.3272 & \sbest{0.2836} & \best{0.2797} & 0.3178 & 0.3175 & 0.3209 \\
        & MUSIQ$\uparrow$ & 55.41 & 57.94 & 57.76 & 64.62 & \best{70.35} & \sbest{66.68} \\
        & C-IQA$\uparrow$ & 0.4269 & 0.4731 & 0.4543 & 0.5411 & \best{0.6209} & \sbest{0.5733} \\
        & F-VQA$\uparrow$ & 0.8075 & 0.8586 & 0.8534 & 0.8592 & \sbest{0.8765} & \best{0.8779} \\
        & DOVER$\uparrow$ & 0.6694 & 0.7075 & 0.6972 & 0.7393 & \best{0.7502} & \sbest{0.7450} \\
        & $E_{warp}\downarrow$ & \sbest{1.48} & \best{1.46} & 1.63 & 1.85 & 2.01 & 2.20 \\
        & tLPIPS$\downarrow$ & 1.87 & \sbest{1.72} & 1.87 & \best{1.69} & \best{1.69} & 2.49 \\
        \hline
        \multirow{9}{*}{RealVSR}
        & PSNR$\uparrow$ & \best{22.00} & \sbest{21.95} & 21.12 & 21.35 & 21.75 & 21.03 \\
        & SSIM$\uparrow$ & \sbest{0.7222} & \best{0.7230} & 0.6431 & 0.6982 & 0.7082 & 0.6330 \\
        & LPIPS$\downarrow$ & 0.1809 & 0.2018 & 0.2049 & \best{0.1678} & \sbest{0.1754} & 0.1893 \\
        & MUSIQ$\uparrow$ & 71.84 & \best{72.59} & 68.95 & 71.86 & \sbest{72.24} & 67.68 \\
        & C-IQA$\uparrow$ & 0.5407 & 0.5450 & 0.4894 & \best{0.5575} & \sbest{0.5547} & 0.4808 \\
        & F-VQA$\uparrow$ & \sbest{0.7861} & 0.7852 & \best{0.7881} & 0.7727 & 0.7768 & 0.7799 \\
        & DOVER$\uparrow$ & \sbest{0.6180} & \best{0.6270} & 0.6045 & 0.5988 & 0.6095 & 0.5820 \\
        & $E_{warp}\downarrow$ & \sbest{2.35} & \best{2.30} & 3.20 & 2.75 & 2.48 & 3.32 \\
        & tLPIPS$\downarrow$ & 1.82 & 1.74 & 2.82 & \best{1.55} & \sbest{1.62} & 2.89 \\
        \hline
        \multirow{5}{*}{MovieLQ}
        & MUSIQ$\uparrow$ & 56.34 & 56.98 & 53.09 & \sbest{65.48} & \best{65.51} & 61.08 \\
        & C-IQA$\uparrow$ & 0.4622 & 0.5071 & 0.4776 & \sbest{0.6128} & \best{0.6468} & 0.5797 \\
        & F-VQA$\uparrow$ & 0.7065 & 0.6790 & 0.6569 & \sbest{0.7970} & \best{0.8035} & 0.7710 \\
        & DOVER$\uparrow$ & 0.5121 & 0.4824 & 0.4481 & \best{0.6194} & \sbest{0.6090} & 0.5622 \\
        & $E_{warp}\downarrow$ & \best{1.67} & \sbest{1.75} & 2.10 & 2.04 & 1.99 & 2.34 \\
        \Xhline{1pt}
    \end{tabularx}
    \vspace{8pt}
    \caption{Propagating the same image prior on UDM10, on the input crop of DiffIR2VR-Zero~\cite{yeh2024diffir2vr}. Top: DiffBIR~\cite{lin2024diffbir} prior; bottom: one PiSA-SR anchor of the first frame, computed on this crop and shared by all methods ($E_{warp}\times10^{3}$, tLPIPS${}\times10^{2}$). \textbf{Best} per block.}
    \vspace{-8pt}
    \label{tab:diffir2vr}
    \setlength{\tabcolsep}{1.2pt}
    \begin{tabular*}{\columnwidth}{@{\extracolsep{\fill}}l ccccccc@{}}
        \toprule
        Method & PSNR$\uparrow$ & SSIM$\uparrow$ & LPIPS$\downarrow$ & MUSIQ$\uparrow$ & DOVER$\uparrow$ & $E_{warp}\!\downarrow$ & tLPIPS$\downarrow$ \\
        \midrule
        \multicolumn{8}{c}{\emph{DiffBIR prior}} \\
        \dashedmidrule
        DiffIR2VR-Zero & 24.36 & 0.670 & 0.470 & 47.11 & 0.309 & 2.80 & 7.84 \\
        SparkVSR-Pro & \textbf{24.81} & \textbf{0.691} & \textbf{0.355} & \textbf{62.86} & \textbf{0.597} & \textbf{1.90} & \textbf{1.83} \\
        \midrule
        \multicolumn{8}{c}{\emph{PiSA-SR anchor}} \\
        \dashedmidrule
        Per-frame PiSA-SR & 23.15 & 0.659 & 0.364 & 66.36 & 0.560 & 3.62 & 7.48 \\
        \;+ DVP & 23.11 & \textbf{0.720} & 0.449 & 32.93 & 0.209 & \textbf{1.04} & 2.16 \\
        \;+ AIOD & 23.27 & 0.678 & 0.355 & 64.49 & 0.531 & 2.42 & 5.75 \\
        AnyV2V & 20.66 & 0.670 & 0.367 & 58.09 & 0.614 & 2.21 & 1.79 \\
        SparkVSR-Pro & \textbf{23.62} & 0.664 & \textbf{0.333} & \textbf{69.46} & \textbf{0.666} & 2.25 & \textbf{1.55} \\
        \bottomrule
    \end{tabular*}
\end{table}

\subsection{Comparisons}
\label{sec:comparisons}

We compare SparkVSR and Pro against STAR~\cite{xie2025star}, DOVE~\cite{chen2025dove}, SeedVR2 (3B/7B)~\cite{wang2025seedvr2} and FlashVSR (Tiny/Full)~\cite{zhuang2025flashvsr}. We restore codec I-frames on MovieLQ and only the first frame elsewhere. All anchors come from the LR input. Supplementary Sec.~S3 documents corrections to the conference evaluation of STAR and SeedVR2.

\vspace{1em}
\noindent\textbf{Quantitative evaluation.} Table~\ref{tab:main_results_final} shows three findings. First, with a reference, SparkVSR-Pro sets the state of the art in perceptual quality: it ranks first or second in MUSIQ, CLIP-IQA, FasterVQA and DOVER on every benchmark, first in $16$ of these $20$ cases, including MUSIQ on all five. Second, without a reference, it stays close to the most faithful methods: its PSNR trails the best by only $0.13$--$0.42$\,dB on the four ground-truth benchmarks, and its LPIPS is the second lowest on UDM10 and SPMCS. A single model thus spans the range from fidelity (without a reference) to perception (with a reference). Anchoring moves the operating point toward perception: with the PiSA-SR reference, SparkVSR-Pro gives up $1.6$--$2.3$\,dB PSNR on the four ground-truth benchmarks and gains $2.9$--$12.6$ MUSIQ, and the RFG scale (Sec.~\ref{sec:ablation}) selects any point in between. Third, SparkVSR-Pro improves on the conference model. With the PiSA-SR reference it improves fidelity and perception together: PSNR rises by $0.47$--$0.87$\,dB and LPIPS drops on all four ground-truth benchmarks, while the no-reference image and video quality metrics improve in $17$ of $20$ cases. Without a reference it keeps PSNR within $0.42$\,dB of the conference model, yet lowers LPIPS by $0.02$--$0.04$ on the synthetic benchmarks and raises MUSIQ and CLIP-IQA on all five, consistent with the longer Stage-2 window and warping objective ablated in Sec.~\ref{sec:ablation}.

With Nano-Banana-Pro anchors, Pro leads all three variants in MUSIQ on each benchmark (Table~\ref{tab:main_pisa}).

\vspace{1em}
\noindent\textbf{Temporal consistency.} Reference-free Pro ranks first or second in $E_{warp}$ on every benchmark (Table~\ref{tab:main_results_final}). PiSA-SR anchors raise $E_{warp}$, but Pro still improves on the anchored conference model on all five datasets and ranks first or second in tLPIPS on all four paired datasets. Blur can also reduce warping error. STAR has the lowest $E_{warp}$ on UDM10 and YouHQ40 yet the highest tLPIPS on three paired datasets.

\vspace{1em}
\noindent\textbf{Same image prior.} We compare Pro with DiffIR2VR-Zero~\cite{yeh2024diffir2vr} on its UDM10 crop using the same DiffBIR prior~\cite{lin2024diffbir} (50 steps, guidance scale $4.0$). DiffIR2VR-Zero restores every frame and combines latent warping with token merging. Pro propagates only the restored first frame. Although Pro's anchor and the first output of DiffIR2VR-Zero have similar PSNR ($24.5$ vs.\ $24.7$\,dB), Pro improves every clip-level metric (Table~\ref{tab:diffir2vr}, top). MUSIQ rises from $47.1$ to $62.9$, DOVER nearly doubles, and tLPIPS falls from $7.84$ to $1.83$.

\begin{figure*}[!t]
  \centering
  \includegraphics[width=\textwidth]{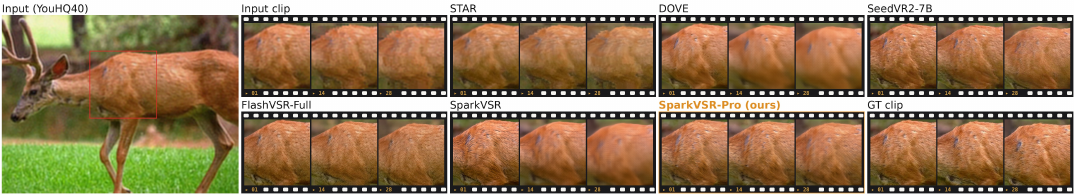}\\[3pt]
  \includegraphics[width=\textwidth]{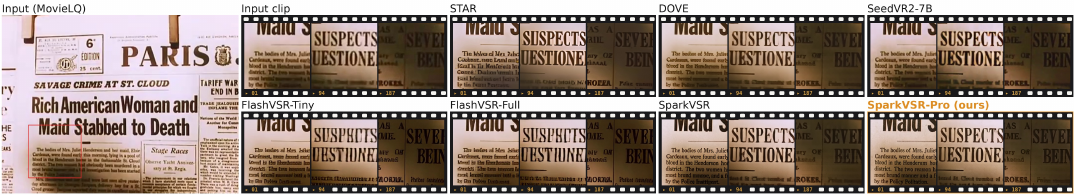}
  \vspace{-20pt}
  \caption{Temporal detail on YouHQ40 (top) and MovieLQ (bottom). Each row shows the LR frame and the marked region at three times. SparkVSR and Pro use Nano-Banana-Pro anchors on the first frame of YouHQ40 and on MovieLQ codec I-frames. MovieLQ has no ground truth.}
  \label{fig:film_gt}
\end{figure*}

\vspace{1em}
\noindent\textbf{Same anchor.} We give all methods the same PiSA-SR restoration of the first frame on this crop (Table~\ref{tab:diffir2vr}, bottom). Per-frame PiSA-SR incurs nearly five times Pro's tLPIPS ($7.48$ vs.\ $1.55$). Deep Video Prior (DVP)~\cite{lei2020dvp} reduces flicker but loses detail (MUSIQ $32.9$), while All-in-One Deflicker (AIOD)~\cite{lei2023blind} leaves tLPIPS at $5.75$. First-frame editing with AnyV2V~\cite{ku2024anyv2v} matches Pro in $E_{warp}$ ($2.21$ vs.\ $2.25$) but loses $3.0$\,dB PSNR. Pro leads in PSNR, LPIPS, MUSIQ, DOVER and tLPIPS with one ISR call per clip. Cropping the full-frame anchor instead recovers the scores of Table~\ref{tab:main_results_final} to within $0.01$\,dB and $0.2$ MUSIQ. Supplementary Sec.~S3 evaluates direct replacement and flow-guided blending.

\vspace{1em}
\noindent\textbf{Visual comparisons.} In Fig.~\ref{fig:film_gt}, Pro preserves the deer's fur as the distance from the anchor grows, while SparkVSR and DOVE lose texture. On MovieLQ, both SparkVSR models keep the newspaper headline legible throughout the pan. Supplementary Fig.~S3 shows UDM10 and SPMCS.

\subsection{The Keyframe Control Interface}
\label{sec:controllability}
\begin{figure}[!t]
  \centering
  \includegraphics[width=\columnwidth]{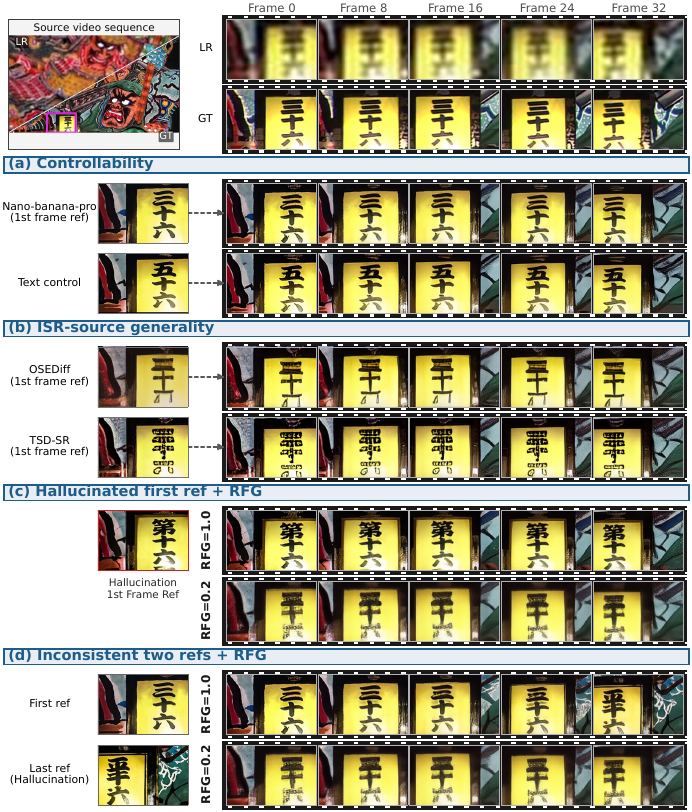}
  \vspace{-20pt}
  \caption{\textbf{The keyframe control interface.} (a)--(b) vary the anchor, (c)--(d) how strongly it is followed. (a)~Text edits made through the ISR prompt on one anchor propagate across the sequence; (b)~any ISR model can produce the anchor; (c)--(d)~reference-free guidance (RFG) contains a hallucinated anchor and two inconsistent anchors.}
  \label{fig:controllability}
\end{figure}

Keyframe conditioning exposes two distinct controls: \emph{what} the anchor asserts, authored through the ISR stage, and \emph{how strongly} the model is made to follow it, set by the reference-free guidance introduced in our conference paper~\cite{yu2026sparkvsr}. Figure~\ref{fig:controllability} follows this split, (a)--(b) varying the anchor and (c)--(d) the adherence; Sec.~\ref{sec:ablation} quantifies the guidance sweep and how far an anchor reaches.

\vspace{1mm}
\noindent\textbf{Authoring the anchor (i): content-level edit propagation.} The content of an anchor is not fixed by the LR input---it is authored by the user through the interactive ISR prompt. When such a prompt-level semantic edit is applied to a single anchor, the model renders the edited content consistently across the sequence (Fig.~\ref{fig:controllability}(a)), rather than treating the anchor as a texture exemplar.

\vspace{1mm}
\noindent\textbf{Authoring the anchor (ii): ISR-source generality.} With anchors from OSEDiff~\cite{wu2024one} and TSD-SR~\cite{dong2025tsd} (Fig.~\ref{fig:controllability}(b)), the model propagates each source's distinct restoration style. PiSA-SR improves all four perceptual metrics over reference-free Pro on all five benchmarks, as does Nano-Banana-Pro except on RealVSR (Tables~\ref{tab:main_results_final} and~\ref{tab:main_pisa}).

\vspace{1mm}
\noindent\textbf{Setting the adherence: failure containment via RFG.} Anchors can be wrong in two ways. A single anchor may be hallucinated, i.e., the ISR model invents structure absent from the LR frame (Fig.~\ref{fig:controllability}(c)); or two anchors within the same shot may disagree with each other (Fig.~\ref{fig:controllability}(d)). In both cases the guidance scale $s$ behaves as a continuous containment knob: at $s\!=\!1.0$ the model faithfully propagates the anchor \emph{including} its error, while at $s\!=\!0.2$ the output is smoothly re-grounded in the LR video and the hallucinated or inconsistent content is suppressed.

\subsection{Ablation Study}
\label{sec:ablation}
\setcounter{topnumber}{1}
\begin{table}[t]
    {%
    \centering
    \footnotesize
    \renewcommand{\arraystretch}{1.2}
    \setlength{\tabcolsep}{1.5pt}
    \caption{Stage-2 temporal window and warping objective on UDM10 (PiSA-SR reference; $E_{warp}\times10^{3}$). \textbf{Best} and \underline{second best} per column are highlighted.}
    \vspace{-8pt}
    \label{tab:ablation_temporal}
    \begin{tabular*}{\columnwidth}{@{\extracolsep{\fill}}l cccccc@{}}
        \toprule
        Stage 2 & PSNR$\uparrow$ & SSIM$\uparrow$ & LPIPS$\downarrow$ & MUSIQ$\uparrow$ & DOVER$\uparrow$ & $E_{warp}\downarrow$ \\
        \midrule
        2 f (conf.) & 23.43 & 0.6710 & 0.3548 & 67.52 & 0.6411 & 2.30 \\
        5 f & \textbf{24.20} & \textbf{0.6936} & \textbf{0.3334} & 67.06 & 0.6372 & \textbf{1.99} \\
        9 f & \underline{24.04} & \underline{0.6814} & 0.3381 & 68.18 & 0.6409 & 2.17 \\
        17 f & 23.67 & 0.6649 & 0.3409 & \textbf{68.66} & \textbf{0.6616} & 2.22 \\
        17 f + $\mathcal{L}_{warp}$ (Pro) & 23.90 & 0.6751 & \underline{0.3346} & \underline{68.45} & \underline{0.6513} & \underline{2.15} \\
        \bottomrule
    \end{tabular*}
    \par}
    \vspace{-8pt}
\end{table}

\begin{figure}[t]
    \centering
    \includegraphics[width=\columnwidth]{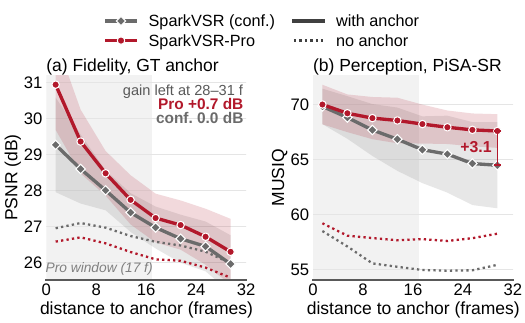}
    \vspace{-14pt}
    \caption{\textbf{Propagation distance of one anchor on UDM10.} Output quality vs.\ distance to a single anchor at frame~$0$, with (solid) and without (dotted) the anchor, averaged over the ten clips in bins of four frames. (a)~PSNR with the ground-truth frame as anchor; (b)~MUSIQ with the PiSA-SR anchor. Gray: the 17-frame Stage-2 window of SparkVSR-Pro; bands: variation across clips after removing each clip's mean level.}
    \label{fig:propagation}
    \vspace{8pt}
    \includegraphics[width=\columnwidth]{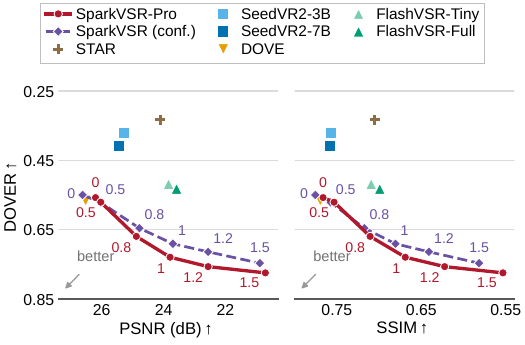}
    \vspace{-20pt}
    \caption{Perception--distortion trade-off on UDM10: PSNR (left) and SSIM (right) vs.\ DOVER. Curves sweep the RFG scale $s$ (numbers at the points) under the same Nano-Banana-Pro anchors; markers are baselines. Axes are reversed, so better is toward the bottom left.}
    \label{fig:tradeoff_plot}
    \vspace{-8pt}
\end{figure}

We test the Stage-2 changes, propagation distance and RFG. Supplementary Sec.~S5 reports training-stage and reference-dropout ablations and visualizes temporal consistency.

\vspace{1em}
\noindent\textbf{Stage-2 temporal window and warping objective.} Table~\ref{tab:ablation_temporal} ablates the two ingredients that distinguish SparkVSR-Pro from the conference model on UDM10: the Stage-2 temporal window, swept from $2$ to $17$ frames, and the warping objective. Moving from $2$ to $5$ frames, which also changes Stage~2 from per-frame to whole-clip VAE encoding, gives the best PSNR, SSIM, LPIPS and $E_{warp}$ but no gain in MUSIQ or DOVER. Longer windows then raise MUSIQ and DOVER, up to $68.66$ and $0.662$ at $17$ frames, at the cost of the other four metrics. Adding $\mathcal{L}_{warp}$ at $17$ frames recovers part of this cost (PSNR $23.67\!\to\!23.90$, $E_{warp}$ $2.22\!\to\!2.15$) while keeping MUSIQ and DOVER above those of every shorter window. We choose the long window for its perceptual quality and use $\mathcal{L}_{warp}$ to limit its fidelity cost. The full configuration, adopted as SparkVSR-Pro, improves on the conference model in every column.

\vspace{1em}
The $X$--$T$ slices in Supplementary Fig.~S4 show smoother trajectories with Pro on YouHQ40 and UDM10.

\vspace{1em}
\noindent\textbf{Propagation distance of an anchor.} Fig.~\ref{fig:propagation} measures how far the information of a single anchor reaches in the conference model and in SparkVSR-Pro. On UDM10, one anchor is placed at the first frame, and each output frame is evaluated as a function of its distance to the anchor, with and without the anchor. To separate propagation from the quality of the ISR model, the fidelity panel uses the ground-truth frame as the anchor; the perception panel uses the PiSA-SR anchor. With a ground-truth anchor, SparkVSR-Pro gains more already next to the anchor ($4.4$ vs.\ $2.3$\,dB over the first four frames), and the difference persists along the clip: at $28$--$31$ frames the gain of the conference model has vanished, whereas SparkVSR-Pro still gains $0.7$\,dB and keeps more of the anchor on $9$ of the $10$ clips. With a PiSA-SR anchor, both models start from the same MUSIQ at the anchor; at $28$--$31$ frames the conference model has dropped to $64.4$ and SparkVSR-Pro only to $67.5$, higher on $8$ of the $10$ clips. With the same Stage-1 model and conditioning design, the revised Stage-2 training preserves an anchor benefit beyond the 17-frame training window.

\vspace{1em}
\noindent\textbf{Perception--distortion trade-off and RFG.} Fig.~\ref{fig:tradeoff_plot} sweeps the RFG scale $s$ from $0$ to $1.5$ on UDM10 for the conference SparkVSR and SparkVSR-Pro with identical Nano-Banana-Pro anchors, so that the two curves differ only in the model. For both, increasing $s$ monotonically lowers PSNR and SSIM while raising DOVER, so a single scalar exposes a family of operating points along the perception--distortion trade-off~\cite{blau2018perception}. SparkVSR-Pro stays within $0.2$\,dB PSNR of the conference model at every $s>0$ while improving DOVER from $s=0.8$ onward (e.g., $0.690\!\to\!0.729$ at $s=1$), and reaches the highest DOVER of all operating points at $s=1.5$ ($0.774$). These operating points dominate STAR, SeedVR2 and FlashVSR---at a PSNR comparable to FlashVSR-Full, SparkVSR-Pro reaches a markedly higher DOVER---and lie close to DOVE's operating point near the high-fidelity end. Figure~\ref{fig:controllability}(c)--(d) shows the visual effect of $s$.

\subsection{Agentic Keyframe Curation}
\label{sec:agent_exp}
\vspace{1mm}
\subsubsection{Datasets and Protocol}
\label{sec:agent_setup}
\noindent\textbf{Data.} MovieLQ-MS contains 42 shots from ten archival clips without ground truth. UGC-MS contains 24 clips from YouTube UGC~\cite{wang2019youtube} degraded with RealBasicVSR~\cite{chan2022investigating}. We split by source video into 12 calibration clips (41 shots) and 12 test clips (40 shots). Both datasets use 297-frame clips. Supplementary Sec.~S6 gives provenance, release details and evaluation protocols.

\vspace{1mm}
\noindent\textbf{Protocol.} All methods use Pro ($\times4$, $s=1$) and share a bank of Nano-Banana-Pro anchors on MovieLQ-MS or PiSA-SR anchors on UGC-MS. Only anchor count and placement vary. Verification rejects $39$ of $721$ first draws on MovieLQ-MS and recovers $30$ by redrawing (Supplementary Table~S2). We average metrics over clips and exclude cuts from $E_{warp}$. Gemini~3 Flash is the default selector.

\vspace{1mm}
\noindent\textbf{Blind evaluation.} Ten raters per dataset scored shot pairs from $-2$ to $+2$. We average the ratings per pair. Positive scores favor anchoring or rollback. A clear improvement requires at least five $+2$ votes. MovieLQ-MS covers 42 selection pairs and 16 rollback pairs (Krippendorff's $\alpha=0.52$). UGC-MS ratings cover only the 41 calibration shots.

\vspace{1mm}
\noindent\textbf{Critic calibration.} The critic is calibrated on the $42$ MLLM-selected MovieLQ-MS shots before rollback, whose outputs do not depend on it: $\sigma_{\mathrm{NIQE}}$ and $\sigma_{\mathrm{DOVER}}$ are computed over these shots without ratings, and $\tau$ is set by Youden's $J$ to separate the clearly improved shots from the rest, labeled insufficiently improved. UGC-MS keeps the metric combination and scales and refits only $\tau$ on its calibration split ($\tau=0.719$).

\subsubsection{Anchor Budget and Placement}
\label{sec:agent_placement}
\noindent\textbf{Budget.} Nine uniform anchors improve DOVER by $0.152$ and NIQE by $1.58$ over reference-free restoration (Table~\ref{tab:agent_ablation}). Increasing the budget to 17 gains only another $0.015$ and $0.16$, respectively, while warping error grows. We therefore use nine anchors before rollback (Supplementary Fig.~S5).

\begin{table}[t]
    {%
    \centering
    \scriptsize
    \renewcommand{\arraystretch}{1.08}
    \setlength{\tabcolsep}{2.0pt}
    \caption{Anchor budget and placement on MovieLQ-MS. C-IQA: CLIP-IQA; $K$: anchors per clip; Int.: frames per anchor; shaded: chosen budget; gray: larger budgets; RB: rollback; $^\dagger$SparkVSR-Agent; Random: mean${}\pm{}$std of three seeds; MLLM selection: the Gemini run that rollback builds on, one of three Gemini runs in Supplementary Table~S7; $E_{warp}\times10^{3}$. \textbf{Best} and \underline{second best} among the $9$-anchor arms and rollback.}
    \vspace{-8pt}
    \label{tab:agent_ablation}
    \begin{tabularx}{\columnwidth}{@{}l rr *{5}{Y}@{}}
        \toprule
        Method & $K$ & Int. & NIQE$\downarrow$ & MUSIQ$\uparrow$ & C-IQA$\uparrow$ & DOVER$\uparrow$ & $E_{warp}\downarrow$ \\
        \midrule
        Reference-free & 0 & -- & 6.546 & 43.71 & 0.345 & 0.587 & 0.430 \\
        \dashedmidrule
        \multirow{7}{*}{Uniform} & 3 & 99 & 5.807 & 50.64 & 0.396 & 0.663 & 0.446 \\
         & 5 & 59 & 5.462 & 53.34 & 0.415 & 0.694 & 0.465 \\
         & 7 & 42 & 5.185 & 55.69 & 0.434 & 0.705 & 0.471 \\
         & \cellcolor{gray!14}9 & \cellcolor{gray!14}33 & \cellcolor{gray!14}4.969 & \cellcolor{gray!14}57.24 & \cellcolor{gray!14}0.452 & \cellcolor{gray!14}0.739 & \cellcolor{gray!14}\underline{0.492} \\
         & \textcolor{black!45}{13} & \textcolor{black!45}{23} & \textcolor{black!45}{4.981} & \textcolor{black!45}{57.78} & \textcolor{black!45}{0.452} & \textcolor{black!45}{0.723} & \textcolor{black!45}{0.489} \\
         & \textcolor{black!45}{17} & \textcolor{black!45}{17} & \textcolor{black!45}{4.813} & \textcolor{black!45}{58.93} & \textcolor{black!45}{0.468} & \textcolor{black!45}{0.754} & \textcolor{black!45}{0.525} \\
         & \textcolor{black!45}{25} & \textcolor{black!45}{12} & \textcolor{black!45}{4.645} & \textcolor{black!45}{59.71} & \textcolor{black!45}{0.475} & \textcolor{black!45}{0.776} & \textcolor{black!45}{0.556} \\
        \dashedmidrule
        Codec I-frames & 4.4 & 68 & 5.224 & 54.72 & 0.429 & 0.720 & 0.474 \\
        Random & 9 & 33 & \makecell{5.267\\[-2pt]{\tiny$\pm$0.072}} & \makecell{55.26\\[-2pt]{\tiny$\pm$1.03}} & \makecell{0.435\\[-2pt]{\tiny$\pm$0.010}} & \makecell{0.709\\[-2pt]{\tiny$\pm$0.008}} & \makecell{\textbf{0.469}\\[-2pt]{\tiny$\pm$0.010}} \\
        MLLM selection & 9 & 33 & 4.878 & 58.02 & 0.462 & \underline{0.753} & 0.523 \\
        \;+ RB, NIQE rule & 10.5 & 28 & \underline{4.806} & \underline{58.60} & \underline{0.465} & 0.751 & 0.526 \\
        \;+ RB, gap rule$^\dagger$ & 10.3 & 29 & \textbf{4.788} & \textbf{58.76} & \textbf{0.466} & \textbf{0.760} & 0.529 \\
        \bottomrule
    \end{tabularx}
    \par}

\end{table}

\vspace{1mm}
\noindent\textbf{Where to place them.} At this budget (bottom of Table~\ref{tab:agent_ablation}), MLLM selection outperforms uniform and random placement on all four spatial metrics. Random placement, without a coverage constraint, is the weakest $9$-anchor arm. In the blind evaluation against the reference-free run, MLLM-selected anchors receive a positive mean score on all $42$ shots, and $32$ shots are clearly improved.

\vspace{1mm}
\noindent\textbf{Selector robustness.} Gemini~3 Flash, Kimi-K3~\cite{moonshot2026kimik3} and open-weight Qwen3-VL-32B~\cite{qwen2025qwen3vl} each beat uniform placement on all four spatial metrics in all three runs (Supplementary Table~S7).

\subsubsection{Reflection: Critic and Rollback}
\label{sec:agent_reflection}
\noindent\textbf{Choosing the reflection signal.} Table~\ref{tab:critic_signal} compares the per-shot gaps of common no-reference metrics, including UVQ~1.5~\cite{wang2026exploring}, with the ten raters' preference. Among single signals, DOVER, NIQE and UVQ agree best (AUC $0.844$, $0.803$ and $0.791$), and MUSIQ, CLIP-IQA and FasterVQA less (AUC $\le0.691$). Averaging two std-normalized gaps helps only when both are strong: a weak partner pulls a strong signal down (NIQE + MUSIQ and NIQE + FasterVQA fall below NIQE alone), whereas NIQE + DOVER, which combines per-frame naturalness with video-level quality, ranks first among all signals and pairs ($\rho=0.582$, AUC $0.847$). Larger or learned combinations do not pay off: all six signals reach AUC $0.784$ when averaged and $0.703$ with a logistic regression cross-validated over clips. We therefore use NIQE + DOVER as the critic $Q$ of Sec.~\ref{sec:agent}.

\vspace{1mm}
\noindent\textbf{Trigger evaluation.} Youden's $J$ places the trigger at $\tau=1.67$, which flags $9$ of the $10$ insufficiently improved shots and $6$ of the $32$ clearly improved ones (Supplementary Fig.~S6). Refitted on nine clips at a time ($\tau$ between $1.62$ and $1.72$), it catches $8$ of the $10$ on the held-out clips with the same $6$ false triggers, so the operating point carries over to held-out clips.

\begin{table}[t]
    {%
    \centering
    \footnotesize
    \renewcommand{\arraystretch}{1.12}
    \setlength{\tabcolsep}{3pt}
    \caption{Agreement of no-reference signals with blind preference (ten raters, $42$ shots). $\rho$: Spearman correlation with the mean rating; AUC: detection of clear improvement; F/V: frame/video level; Corr.: gap correlation of a pair; other pairs: AUC $\le0.787$. $^\dagger$Cross-validated over clips. \textbf{Best} and \underline{second best} per column.}
    \vspace{-8pt}
    \label{tab:critic_signal}
    \begin{tabular*}{\columnwidth}{@{\extracolsep{\fill}}l cc cc@{}}
        \toprule
        Signal & Type & Corr. & $\rho\uparrow$ & AUC$\uparrow$ \\
        \midrule
        MUSIQ      & F & -- & 0.319 & 0.691 \\
        CLIP-IQA   & F & -- & 0.367 & 0.669 \\
        NIQE       & F & -- & 0.571 & 0.803 \\
        FasterVQA  & V & -- & $-$0.032 & 0.475 \\
        DOVER      & V & -- & 0.524 & \underline{0.844} \\
        UVQ~1.5~\cite{wang2026exploring} & V & -- & 0.551 & 0.791 \\
        \dashedmidrule
        NIQE + MUSIQ        & F+F & 0.66 & 0.467 & 0.759 \\
        DOVER + UVQ~1.5     & V+V & 0.69 & 0.558 & 0.825 \\
        NIQE + FasterVQA    & F+V & 0.32 & 0.398 & 0.697 \\
        NIQE + UVQ~1.5      & F+V & 0.77 & \underline{0.575} & 0.809 \\
        All six (logistic)$^\dagger$ & -- & -- & 0.434 & 0.703 \\
        \dashedmidrule
        NIQE + DOVER (ours) & F+V & 0.55 & \textbf{0.582} & \textbf{0.847} \\
        \bottomrule
    \end{tabular*}
    \par}
\end{table}

\begin{table}[t]
    {\setcaptype{figure}%
  \centering
  \includegraphics[width=\columnwidth,trim=0 6pt 0 0,clip]{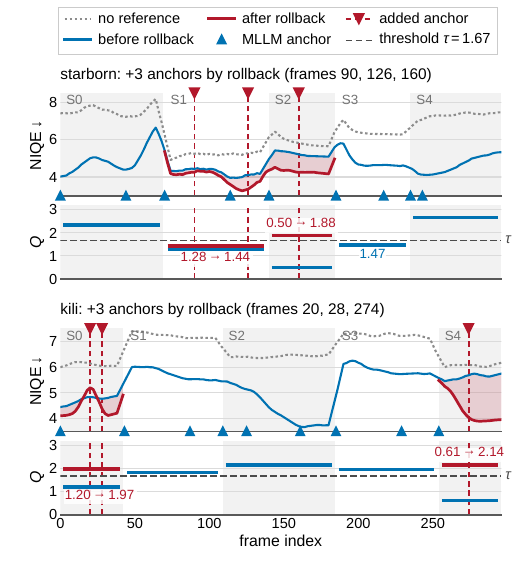}\vspace{-8pt}
  \caption{\textbf{Shot-level rollback (gap rule) on two MovieLQ-MS clips.} For each clip, top: per-frame NIQE of the reference-free run and of the anchored run before and after rollback (red only in the shots it changed); bottom: per-shot critic score $Q$ against $\tau$, with before$\,\rightarrow\,$after values for the changed shots. S0--S4: shots.}
  \label{fig:rollback_pair}
    \par}
    \vspace{8pt}
    {%
    \centering
    \scriptsize
    \renewcommand{\arraystretch}{1.12}
    \setlength{\tabcolsep}{1.5pt}
    \newcommand{\hd}[1]{{\fontsize{6}{7}\selectfont #1}}   %
    \caption{Keyframe selection on the UGC-MS test split (PiSA-SR anchors, $40$ shots). $K$: anchors per clip; RB: gap-rule rollback ($\tau=0.719$); $^\dagger$SparkVSR-Agent; Random: mean${}\pm{}$std of three seeds; $E_{warp}\times10^{3}$, tLPIPS${}\times10^{2}$. \textbf{Best} and \underline{second best} among anchored arms.}
    \vspace{-8pt}
    \label{tab:agent_ugcms}
    \begin{tabular*}{\columnwidth}{@{\extracolsep{\fill}}l c ccc cc >{\color{black!55}}c >{\color{black!55}}c@{}}
        \toprule
        & & \multicolumn{3}{c}{\hd{Spatial}} & \multicolumn{2}{c}{\hd{Temporal}} & \multicolumn{2}{c}{\hd{\textcolor{black!55}{Fidelity}}} \\
        \cmidrule(lr){3-5}\cmidrule(lr){6-7}\cmidrule(l){8-9}
        \fontsize{6}{7}\selectfont Method & \fontsize{6}{7}\selectfont $K$ & \hd{NIQE$\downarrow$} & \hd{MUSIQ$\uparrow$} & \hd{DOVER$\uparrow$} & \hd{$E_{warp}\downarrow$} & \hd{tLPIPS$\downarrow$} & \hd{PSNR$\uparrow$} & \hd{LPIPS$\downarrow$} \\
        \midrule
        Reference-free & 0 & 4.702 & 57.85 & 0.541 & 0.767 & 2.79 & 24.78 & 0.292 \\
        \dashedmidrule
        Random  & 9 & 4.382 & 66.48 & 0.567 & \textbf{0.854} & 2.60 & \textbf{23.70} & \textbf{0.313} \\[-1.5pt]
                &   & {\tiny$\pm$0.017} & {\tiny$\pm$0.21} & {\tiny$\pm$0.003} & {\tiny$\pm$0.012} & {\tiny$\pm$0.02} & {\tiny$\pm$0.08} & {\tiny$\pm$0.003} \\
        Uniform & 9 & 4.322 & 67.41 & 0.570 & \underline{0.875} & 2.57 & \underline{23.56} & \underline{0.314} \\
        MLLM    & 9 & \underline{4.284} & \underline{67.61} & \underline{0.579} & 0.946 & \underline{2.47} & 23.20 & 0.319 \\
        \;+ RB$^\dagger$ & 10.3 & \textbf{4.249} & \textbf{67.80} & \textbf{0.581} & 0.943 & \textbf{2.44} & 23.16 & 0.320 \\
        \bottomrule
    \end{tabular*}
    \par}
\end{table}

\vspace{1mm}
\noindent\textbf{Rollback.} With this trigger, the critic flags $15$ of the $42$ shots; the gap rule changes $8$ of them with $13$ added anchors ($1.3$ per clip) and leaves the others unchanged because no added anchor raised $Q$. With $10.3$ anchors per clip, the full agent matches uniform placement with $17$ (Table~\ref{tab:agent_ablation})---better on NIQE and DOVER, within $0.2$ MUSIQ and $0.002$ CLIP-IQA, at a similar warping error ($0.529$ vs.\ $0.525$)---retaining $39\%$ fewer anchors. Relative to uniform placement with $17$ anchors, estimated API charges fall by about $35\%$, while the VSR model processes $3.3\times$ as many frames (supplementary Table~S3). With the leave-one-clip-out thresholds, the critic flags the same shots except one that rollback leaves unchanged, so the rollback result and the $39\%$ reduction in retained anchors are unchanged. The NIQE rule instead costs more anchors ($10.5$ per clip) and lowers DOVER. In the blind before/after comparison, the post-rollback output is preferred on all $8$ shots changed by the gap rule (mean $1.05$) and on $9$ of the $10$ changed by the NIQE rule (mean $0.54$, one tie), with no negative mean for either; we therefore adopt the gap rule.

\vspace{1mm}
\noindent\textbf{Rollback case study.} In the two clips of Fig.~\ref{fig:rollback_pair}, the critic flags five of the ten shots: one added anchor raises $Q$ of \texttt{starborn} shot~2 from $0.50$ to $1.88$ and of \texttt{kili} shot~4 from $0.61$ to $2.14$, two raise \texttt{kili} shot~0 from $1.20$ to $1.97$, and two raise \texttt{starborn} shot~1 only from $1.28$ to $1.44$, which stays below $\tau$ but is its best version; \texttt{starborn} shot~3, whose added anchor does not raise $Q$, is left unchanged. Raters prefer all four shots changed in these clips, and unflagged shots keep their scores (within $\pm0.03$), so the extra budget goes only where propagation fell short.

\subsubsection{Generalization on UGC-MS}
\label{sec:agent_ugc}
\noindent With $9$ anchors per clip, MLLM selection improves on uniform placement by small margins in NIQE, MUSIQ and DOVER and more clearly in tLPIPS ($2.47$ vs.\ $2.57$, Table~\ref{tab:agent_ugcms}) and on random placement by a wider margin, at a higher $E_{warp}$ than both ($0.946$ vs.\ $0.875$ and $0.854$). With the calibrated threshold, rollback flags $23$ of the $40$ test shots and changes $11$ of them with $16$ added anchors ($1.3$ per clip); on the changed shots, tLPIPS improves on all $11$ and DOVER on $10$, while $E_{warp}$ is unchanged. The full agent thus gives the best scores of all arms on the three spatial metrics and tLPIPS. 

\vspace{1mm}
\noindent\textbf{Fidelity.} As in Sec.~\ref{sec:comparisons}, anchoring moves the operating point toward perception: all anchored arms trail the reference-free run in PSNR and LPIPS, and among the $9$-anchor arms the perceptual ranking is the reverse of the PSNR ranking.

\begin{table}[t]
    \centering
    \footnotesize
    \renewcommand{\arraystretch}{1.2}
    \setlength{\tabcolsep}{3.9pt}
    \caption{End-to-end efficiency on a single H200 (33-frame chunk, bf16, reference-free; protocol of Table~\ref{tab:runtime}). Before${}\rightarrow{}$after: SparkVSR-Pro${}\rightarrow{}$SparkVSR-Flash. ``VAE share'' is the fraction of wall-clock time spent in the autoencoder; it and the VAE speedup come from a profiling run that times the autoencoder and the transformer separately, FPS and E2E speedup from end-to-end runs.}
    \vspace{-8pt}
    \label{tab:efficiency}
    \begin{tabular}{l cccc}
        \toprule
        Resolution & \makecell{VAE\\speedup} & \makecell{E2E\\speedup} & \makecell{FPS\\(before$\rightarrow$after)} & \makecell{VAE\\share} \\
        \midrule
        1K ($1280{\times}768$)   & $47.4\times$ & $7.9\times$ & $3.34\rightarrow\mathbf{26.3}$ & $89\%{\rightarrow}15\%$ \\
        2K ($2560{\times}1536$)  & $53.5\times$ & $4.3\times$ & $0.719\rightarrow3.09$ & $78\%{\rightarrow}6.2\%$ \\
        4K ($3840{\times}2304$)  & $55.5\times$ & $2.75\times$ & $0.257\rightarrow0.706$ & $65\%{\rightarrow}3.2\%$ \\
        \bottomrule
    \end{tabular}
    \vspace{8pt}
    \renewcommand{\arraystretch}{1.12}
    \setlength{\tabcolsep}{3pt}
    \caption{Runtime on one H200 ($33$ LR frames, $\times4$, bf16, every model resident on the GPU). FPS counts output frames; Mem.: peak memory in GiB. SparkVSR-Pro and SparkVSR-Flash with a reference ($\le\!4\%$ slower than without). $^\ast$With VAE tiling (the untiled decode does not fit). $^\dagger$Derived, not timed jointly: FPS adds the time of one PiSA-SR anchor per $33$ frames, timed alone ($0.153$\,s at 1K, $0.75$\,s at 2K), to that of SparkVSR-Flash. Mem. is the sum of the individual peaks.}
    \vspace{-8pt}
    \label{tab:runtime}
    \begin{tabular*}{\columnwidth}{@{\extracolsep{\fill}}l cc cc@{}}
        \toprule
        & \multicolumn{2}{c}{1K ($1280{\times}768$)} & \multicolumn{2}{c}{2K ($2560{\times}1536$)} \\
        \cmidrule(lr){2-3}\cmidrule(l){4-5}
        Method & FPS$\uparrow$ & Mem.$\downarrow$ & FPS$\uparrow$ & Mem.$\downarrow$ \\
        \midrule
        DOVE           & 3.34  & 23.8 & 0.72 & 26.3 \\
        SeedVR2-3B     & 4.50  & 57.5 & 1.03 & 122.3 \\
        SeedVR2-7B     & 4.22  & 68.7 & 0.96 & 133.7 \\
        FlashVSR-Tiny  & 30.25 & 11.5 & 8.32 & 35.5 \\
        FlashVSR-Full  & 13.70 & 18.9 & 1.24$^\ast$ & 29.8 \\
        \dashedmidrule
        SparkVSR-Pro   & 3.22 & 23.9 & 0.70 & 26.5 \\
        SparkVSR-Flash & 25.62 & 12.1 & 3.04 & 17.0 \\
        \;+ PiSA-SR anchors$^\dagger$ & 22.89 & 12.1${}+{}$6.3 & 2.84 & 17.0${}+{}$13.0 \\
        \bottomrule
    \end{tabular*}
\end{table}

\subsection{Efficiency and the Distilled Tiny VAE}
\label{sec:efficiency}
On one H200, the tiny VAE accelerates encoding and decoding by $47.4$--$55.5\times$, speeding up VSR by $2.75$--$7.9\times$ (Table~\ref{tab:efficiency}). At 1K, the VAE's runtime share falls from $89\%$ to $15\%$. Flash reaches $26.3$ FPS without references and $25.62$ FPS with a supplied anchor, excluding ISR and agent overhead.

\vspace{1mm}
\noindent\textbf{Runtime.} Only FlashVSR-Tiny is faster at both resolutions (Table~\ref{tab:runtime}). With Nano-Banana-Pro anchors, Flash exceeds it in CLIP-IQA and DOVER on all five benchmarks (Tables~\ref{tab:main_results_final} and~\ref{tab:main_pisa}). At 2K, Flash uses $17.0$\,GiB vs.\ $35.5$ for FlashVSR-Tiny. Generating one PiSA-SR anchor per 33 frames adds $0.153$\,s at 1K ($0.75$\,s at 2K), giving an estimated $22.9$ FPS at 1K.

\vspace{1mm}
\noindent\textbf{Quality trade-off.} Averaged over the five benchmarks and both reference modes (Table~\ref{tab:main_pisa}), SparkVSR-Flash trails SparkVSR-Pro by about $3.0$ MUSIQ points and $0.03$ DOVER. Fidelity is largely preserved: on the synthetic benchmarks Flash is within $0.1$\,dB of Pro's PSNR without a reference and $0.3$--$0.6$\,dB above it with one; the largest gap is on RealVSR ($0.7$--$0.8$\,dB). The temporal metrics locate part of the cost: Flash matches the $E_{warp}$ of Pro on UDM10 and SPMCS but has a higher tLPIPS on all four ground-truth benchmarks in both modes, most clearly with Nano-Banana-Pro references (e.g., tLPIPS $2.71$ vs.\ $1.54$ on UDM10).

\section{Conclusion}
In this paper, we presented \textbf{SparkVSR++}, which turns video super-resolution from a black box into a steerable, keyframe-driven process and extends our conference system~\cite{yu2026sparkvsr} along three axes: \emph{interactivity}, \emph{automation} and \emph{efficiency}. We (i) characterized keyframe conditioning as a two-knob interface, in which the anchor sets what is propagated and reference-free guidance sets how strongly, and obtained the \textbf{SparkVSR-Pro} backbone by lengthening the pixel-space training window and adding a flow-warping objective; (ii) built \textbf{SparkVSR-Agent}, a Planning--Execution--Reflection loop that plans, verifies and re-anchors keyframes; and (iii) distilled the video VAE into a tiny autoencoder, giving \textbf{SparkVSR-Flash}, which runs the VSR model at $26.3$ FPS at 1K. Extensive experiments demonstrate state-of-the-art perceptual quality with a reference, competitive temporal consistency and controllable perception--distortion operating points.

\begingroup
\renewcommand{\footnotesize}{\fontsize{7.75bp}{8.6bp}\selectfont}

\endgroup
\clearpage
\setcounter{topnumber}{2}
\setcounter{section}{0}
\setcounter{figure}{0}
\setcounter{table}{0}
\setcounter{equation}{0}
\setcounter{algorithm}{0}
\renewcommand{\theHsection}{supp.\arabic{section}}
\renewcommand{\theHfigure}{supp.\arabic{figure}}
\renewcommand{\theHtable}{supp.\arabic{table}}
\renewcommand{\theHequation}{supp.\arabic{equation}}
\renewcommand{\thesection}{S\arabic{section}}
\renewcommand{\thetable}{S\arabic{table}}
\renewcommand{\thefigure}{S\arabic{figure}}
\renewcommand{\theequation}{S\arabic{equation}}
\renewcommand{\thealgorithm}{S\arabic{algorithm}}
\raggedbottom   %

\lstdefinestyle{prompt}{basicstyle=\ttfamily\fontsize{6.6}{7.7}\selectfont, columns=fullflexible,
  keepspaces=true, breaklines=true, breakindent=0pt, frame=single, framerule=0.4pt,
  rulecolor=\color{black!40}, framesep=3pt, xleftmargin=3.4pt, xrightmargin=3.4pt,
  aboveskip=2pt, belowskip=2pt, showstringspaces=false}

\twocolumn[{%
  \centering
  \pdfbookmark[1]{Supplementary Material}{supplement}
  \vspace*{2pt}
  {\sffamily\fontsize{19}{23}\selectfont Supplementary Material\par}
  \vspace{6pt}
  {\sffamily\fontsize{11}{14}\selectfont SparkVSR++: Interactive Video Super-Resolution via Adaptive Keyframe Propagation\par}
  \vspace{15pt}
}]

\noindent Sections with the prefix S follow the order of the main paper. Sections~\ref{sec:supp_agent} and~\ref{sec:supp_flash} describe the agent and the training schedule for SparkVSR-Flash. Sections~\ref{sec:supp_quant} and~\ref{sec:supp_vis} expand the quantitative and visual comparisons. Section~\ref{sec:supp_ablate} examines training and temporal consistency. Sections~\ref{sec:supp_data} and~\ref{sec:supp_eval} describe the multi-shot evaluation and analyze the agent's decisions. Unprefixed numbers refer to the main paper.

\section{Implementation Details of SparkVSR-Agent}
\label{sec:supp_agent}
Section~3.4 of the main paper describes SparkVSR-Agent and Sec.~4.5 evaluates it. This section gives the remaining details: all settings (Table~\ref{tab:supp_agent_settings}), the prompt, grid and reply format of anchor selection (Sec.~\ref{sec:supp_select}), anchor generation and verification (Sec.~\ref{sec:supp_verify}), the critic and rollback loop (Sec.~\ref{sec:supp_rollback}), and the API cost and VSR workload (Sec.~\ref{sec:supp_agent_cost}). Unless noted, the settings are the same on MovieLQ-MS and UGC-MS.

\begin{table}[t]
    {%
    \centering
    \footnotesize
    \renewcommand{\arraystretch}{1.15}
    \setlength{\tabcolsep}{3pt}
    \caption{Settings of SparkVSR-Agent. $n$: frames per clip; $b$: anchors of a chunk; $s^{\star}$: best-matching zoom of Eq.~(5) of the main paper.}
    \vspace{-8pt}
    \label{tab:supp_agent_settings}
    \begin{tabularx}{\columnwidth}{@{}>{\raggedright\arraybackslash}p{0.205\columnwidth} >{\raggedright\arraybackslash}X@{}}
        \toprule
        Step & Setting \\
        \midrule
        Shots & PySceneDetect content detector~\cite{supp-castellano2024pyscenedetect}, threshold $32$ \\
        Chunks & aligned to shots, at most $192$ frames; longer shots split with an $8$-frame overlap, each overlap frame assigned to one chunk \\
        Anchor slots & one latent slot per $4$ frames from the chunk start; anchors and candidates at slot starts \\
        Budget & $B=\mathrm{round}(n/33)$ per clip ($9$ for $297$ frames), split over chunks by largest remainder, at least $1$ per chunk; first slot of every chunk is an anchor \\
        Candidates & $b-1$ equal parts per chunk; at most $4$ evenly spaced slots per part \\
        MLLM & one call per shot with candidates (grid and prompt, Fig.~\ref{fig:supp_select}); temperature $0$; Gemini~3 Flash~\cite{supp-google2025gemini3flash} (default), Kimi-K3~\cite{supp-moonshot2026kimik3}, Qwen3-VL-32B-Instruct~\cite{supp-qwen2025qwen3vl} (FP8) \\
        Fallback & sharpest candidate (variance of the Laplacian) \\
        Anchors & MovieLQ-MS: Nano-Banana-Pro~\cite{supp-google2025nanobananapro}, task prompt only, 2K, 4:3; UGC-MS: PiSA-SR~\cite{supp-sun2025pixel}, $\times4$ \\
        Verification & Nano-Banana-Pro only: aspect ratio within $0.02$; $|s^{\star}-1|\le0.08$ over $s\in[0.75,1.35]$; PSNR $\ge25$\,dB after a gain--bias fit; up to $3$ draws \\
        Critic & $\Delta_{\mathrm{NIQE}}$ on every fourth frame; $\Delta_{\mathrm{DOVER}}$ on the shot re-encoded at constant rate factor (CRF)~$16$, mean of $4$ seeds; $\sigma_{\mathrm{NIQE}}=0.921$, $\sigma_{\mathrm{DOVER}}=0.0899$ \\
        Trigger & $\tau=1.67$ (MovieLQ-MS), $0.719$ (UGC-MS) \\
        Rollback & gap rule; at most $2$ added anchors per shot; the version with the highest $Q$ is kept (Alg.~\ref{alg:supp_rollback}) \\
        \bottomrule
    \end{tabularx}
    \par}
\end{table}

\begin{figure*}[!t]
\centering
\textbf{(a) Prompt}\par\vspace{2pt}
\begin{lstlisting}[style=prompt]
You are choosing reference frames for a video restoration model.

The model restores a low-quality archival film shot. A few frames of the shot are first restored by a strong image model; the video model then copies fine detail (texture, text, faces, edges) from those restored frames into the frames around them. The better the reference frames, the better the whole shot.

The image shows one shot of 100 frames (frames 56-155).
- Row F: frame(s) 56 -- already used as references. Shown for context only; do not pick them.
- Rows 1-2: the rest of the shot cut into 2 consecutive parts, in time order. Each row shows 4 candidate frames from that part, labelled e.g. "1A" with the frame number.

For EACH row 1-2, choose exactly ONE candidate that will make the best reference for that part. A good reference:
- is sharp: no motion blur, not out of focus, not in the middle of a fade, dissolve or flash;
- shows the important content of that part clearly: faces, text and signage, the main objects, fine texture -- not occluded, not cut off by the frame edge, not too dark;
- is representative of what the viewer sees during that part.
Do NOT prefer a frame just because it looks different from the reference frames already chosen; prefer the frame that shows the part's content most clearly. If the candidates of a row look alike, pick the sharpest.

Return ONLY JSON:
{"shot_summary": "<one sentence>", "picks": [{"row": 1, "choice": "1C", "reason": "<short>"}, ...]}
with exactly one pick for every row 1-2.
\end{lstlisting}
\vspace{4pt}
\textbf{(b) Shot 1: grid and reply}\par\vspace{2pt}
\begin{minipage}[c]{0.6\textwidth}\includegraphics[width=\linewidth]{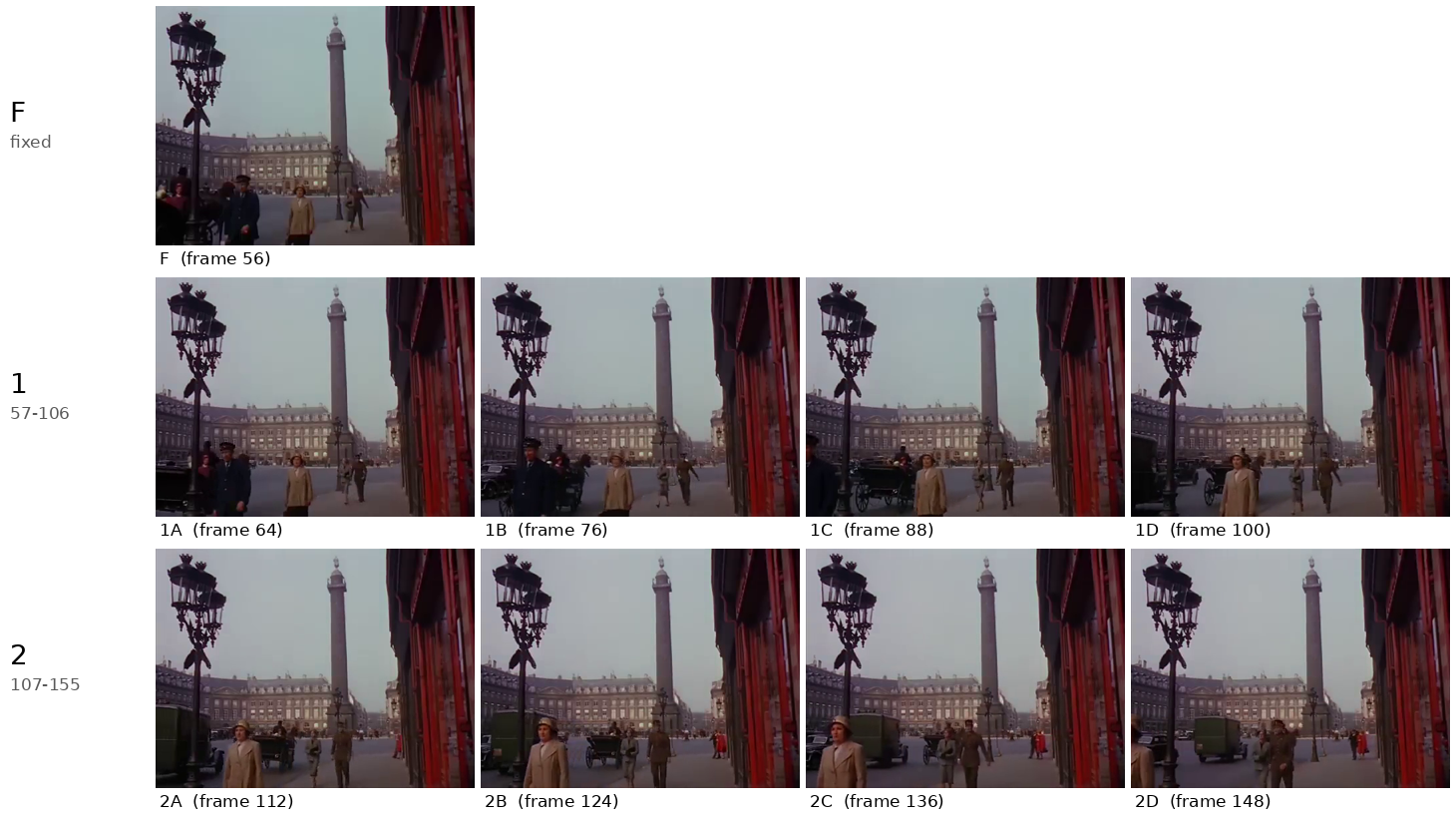}\end{minipage}\hfill
\begin{minipage}[c]{0.385\textwidth}
\begin{lstlisting}[style=prompt]
{
  "shot_summary": "A wide shot of a busy square in Paris featuring pedestrians and a horse-drawn carriage walking past historical buildings and a central column.",
  "picks": [
    {
      "row": 1,
      "choice": "1B",
      "reason": "This frame captures the two main pedestrians with the most detail on their faces and clothing while maintaining sharpness."
    },
    {
      "row": 2,
      "choice": "2D",
      "reason": "It provides a clear, sharp view of the soldier and the architectural details of the square as other subjects move off-camera."
    }
  ]
}
\end{lstlisting}
\end{minipage}\par
\vspace{5pt}
\textbf{(c) Shot 2: grid and reply}\par\vspace{2pt}
\begin{minipage}[c]{0.6\textwidth}\includegraphics[width=\linewidth]{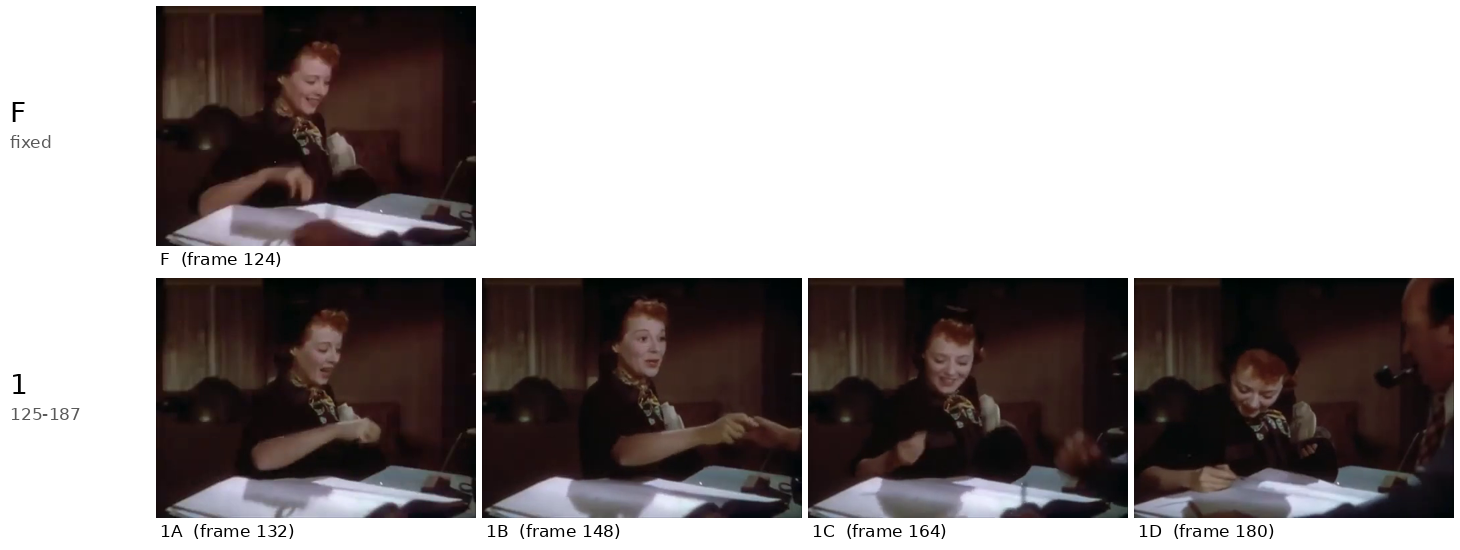}\end{minipage}\hfill
\begin{minipage}[c]{0.385\textwidth}
\begin{lstlisting}[style=prompt]
{
  "shot_summary": "A woman at a desk interacts with someone off-camera and eventually signs a document as a man appears on the right.",
  "picks": [
    {
      "row": 1,
      "choice": "1B",
      "reason": "Provides the clearest, most direct view of the woman's face with minimal motion blur compared to other candidates."
    }
  ]
}
\end{lstlisting}
\end{minipage}\par
\vspace{-4pt}
\caption{\textbf{MLLM anchor selection for two MovieLQ-MS shots}, in the Gemini~3 Flash run of Table~5 of the main paper. (a)~Prompt for shot~1, with its frame range, fixed anchor and number of rows filled in; the prompt for shot~2 differs only in these numbers ($64$ frames, frames $124$--$187$, fixed anchor $124$, one row). (b)~Shot~1, $100$ frames of \emph{The Snows of Kilimanjaro} with $3$ anchors: the grid sent with the prompt and the reply, verbatim; frames $56$ (fixed), $76$ (1B) and $148$ (2D) become anchors. (c)~Shot~2, $64$ frames of \emph{A Star Is Born} with $2$ anchors, laid out as (b). The candidates differ in content, and the MLLM picks the clear view of the face (1B, frame $148$), although 1A is sharper by the variance of the Laplacian.}
\label{fig:supp_select}
\end{figure*}

\subsection{Planning: Anchor Selection}
\label{sec:supp_select}
\noindent\textbf{Shots, chunks and candidates.} Shots are detected with the content detector of PySceneDetect~\cite{supp-castellano2024pyscenedetect} at threshold $32$; on UGC-MS the detected cuts coincide with the cuts made when the clips were assembled. Chunks are aligned to the shots: a shot of up to $192$ frames is one chunk, and a longer shot is split into chunks that overlap by $8$ frames, each overlap frame belonging to one chunk only, so that no anchor falls into two chunks. The model receives a reference at the latent slot of its frame, one slot per four frames counted from the chunk start, so all anchors and candidates are placed on the first frame of a slot. A clip of $n$ frames receives $B=\mathrm{round}(n/33)$ anchors, nine for the $297$-frame clips of both datasets, divided among its chunks in proportion to their length by the largest-remainder method with at least one per chunk. The first slot of every chunk is an anchor. The rest of a chunk with $b$ anchors is cut into $b-1$ equal parts; the slots in each part are its candidates, thinned to four evenly spaced ones when there are more.

\vspace{1mm}
\noindent\textbf{Prompt and grid.} All parts of a shot are shown to the MLLM in one call, as one grid image with the text prompt of Fig.~\ref{fig:supp_select}(a). The grid (Fig.~\ref{fig:supp_select}(b) and~(c)) has a row~F with the fixed anchors, shown for context only, and one row per part, labeled with its number and frame range. Each cell is a frame of the LR input, resized to $320\times240$ ($320\times180$ on the $16{:}9$ UGC-MS) and labeled with its tag (\texttt{1A}, \texttt{1B}, \dots) and frame index. The prompt is filled in with the frame range of the shot, the fixed anchors and the number of rows.

\vspace{1mm}
\noindent\textbf{Reply and fallback.} The reply (Fig.~\ref{fig:supp_select}(b) and~(c)) is parsed row by row. A pick is valid if its row exists and its choice names a candidate of that row; a bare letter (\texttt{C} for \texttt{2C}) is accepted, and only the first pick of a row counts. A row without a valid pick, or every row of the shot if the call fails, takes the sharpest candidate, measured by the variance of the Laplacian of the grayscale LR frame. The fallback was never needed: all $423$ rows of the nine MovieLQ-MS runs of Table~\ref{tab:agent_mllm} ($47$ per run) and all $131$ rows on UGC-MS received a valid pick.

\vspace{1mm}
\noindent\textbf{MLLMs.} All models decode at temperature $0$. Gemini~3 Flash, with low reasoning effort and up to $4096$ output tokens, and Kimi-K3~\cite{supp-moonshot2026kimik3}, with up to $16{,}000$, are called through an OpenAI-compatible API; Qwen3-VL-32B-Instruct~\cite{supp-qwen2025qwen3vl} in FP8 is served with vLLM on one local GPU, with up to $4096$ output tokens. Each run places $90$ anchors, $43$ of them at chunk starts and $47$ picked by the MLLM; the three Qwen3-VL-32B runs differ in $2$ of the $47$ picks, both in one clip, which is why its spread in Table~\ref{tab:agent_mllm} is close to zero.

\subsection{Execution A and Reflection A: Anchor Generation and Verification}
\label{sec:supp_verify}
\noindent\textbf{Nano-Banana-Pro (MovieLQ-MS).} Each selected LR frame is sent to Nano-Banana-Pro~\cite{supp-google2025nanobananapro,supp-zuo2025nano} in its image-editing mode, one image per call, at the 2K resolution setting with a $4{:}3$ aspect ratio and PNG output; a call refused by the content filter is retried, up to three attempts. Every anchor in the reported experiments uses the following task prompt alone: ``Super-Resolution and Restoration Task: Upscale this low-resolution image to high definition. The primary goal is to restore sharpness and clarity by effectively removing all types of degradation, including blur, heavy digital noise, grain, and JPEG compression artifacts.''

The planner can also append a Content Text Prompt (Sec.~3.3 of the main paper). In that mode an MLLM writes a neutral description of the scene, of at most $40$ words and without identities, unreadable text or quality terms, and a free-form note from the user is parsed into lettering (\emph{``$\langle$where$\rangle$ reads $\langle$text$\rangle$''}) and object identities (\emph{``$\langle$where$\rangle$ is $\langle$identity$\rangle$''}), each quoted string copied from the note and checked against it. The reported experiments do not use this mode.

\vspace{1mm}
\noindent\textbf{PiSA-SR (UGC-MS).} Anchors are generated at $\times4$ with the released PiSA-SR~\cite{supp-sun2025pixel} model, with pixel and semantic guidance scales of $1$, AdaIN color alignment and no latent tiling. They are used as generated, without the verification battery.

\begin{table}[t]
    {%
    \centering
    \footnotesize
    \renewcommand{\arraystretch}{1.12}
    \setlength{\tabcolsep}{4pt}
    \caption{Verification battery on the MovieLQ-MS anchor bank (Nano-Banana-Pro), from which all MovieLQ-MS arms draw.}
    \vspace{-8pt}
    \label{tab:supp_battery}
    \begin{tabular*}{\columnwidth}{@{\extracolsep{\fill}}l r@{}}
        \toprule
        Anchors in the bank & $756$ \\
        \quad reused from an earlier run (draw history not kept) & $35$ \\
        \quad drawn for the bank & $721$ \\
        \midrule
        First draw accepted & $682$ \ ($94.6\%$) \\
        First draw rejected & $39$ \ ($5.4\%$) \\
        \quad PSNR below $25$\,dB & $39$ \\
        \quad \quad of which also re-framed ($|s^{\star}-1|>0.08$) & $8$ \\
        \midrule
        Rejected anchors accepted at draw $2$ / draw $3$ & $21$ / $9$ \\
        No accepted draw (best of three kept) & $9$ \\
        Draws in total & $778$ \\
        \bottomrule
    \end{tabular*}
    \par}
\end{table}

\begin{figure}[t]
\centering
\includegraphics[width=\columnwidth]{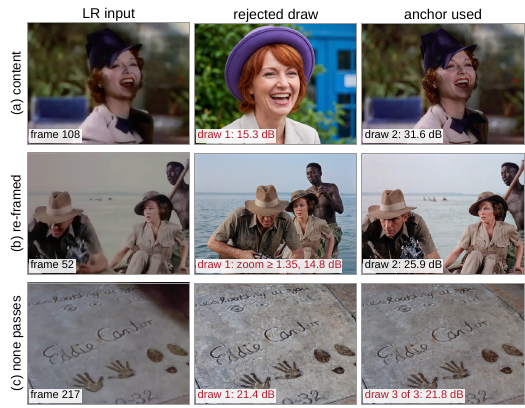}
\vspace{-16pt}
\caption{\textbf{Anchors rejected by the verification battery} on MovieLQ-MS, from \emph{A Star Is Born} (a, c) and \emph{The Snows of Kilimanjaro} (b). Left: the LR frame; middle: the rejected first draw of Nano-Banana-Pro; right: the anchor that is used. Labels give the global PSNR of Eq.~(5) of the main paper and the zoom $s^{\star}$ where its check fails; red: rejected. (a)~The draw replaces the person; (b)~it zooms out and replaces the camera by a rifle; (c)~all three draws keep the content but stay below $25$\,dB, and the one with the highest PSNR is kept.}
\label{fig:supp_reflection_a}
\end{figure}

\vspace{1mm}
\noindent\textbf{Verification battery.} The battery consists of an aspect-ratio check followed by the checks of Eq.~(5) of the main paper, implemented as follows, with $x_{lr}$ the LR frame and $\hat{r}_{\downarrow}$ the HR draw resized bicubically to the LR size.
\begin{itemize}[leftmargin=*, itemsep=1pt, topsep=2pt]
    \item \emph{Aspect ratio.} The aspect ratio of the draw must be within $0.02$ of $4{:}3$.
    \item \emph{Zoom.} Both images are converted to grayscale and standardized to zero mean and unit variance. $\hat{r}_{\downarrow}$ is rescaled about its center by $s\in\{0.75,0.775,\dots,1.35\}$, cropped ($s>1$) or zero-padded ($s<1$) back to the LR size, and correlated with $x_{lr}$; $s^{\star}$ is the scale of the highest correlation, and the draw is rejected if $|s^{\star}-1|>0.08$. $s^{\star}=1.35$ means that the draw needs at least this zoom.
    \item \emph{Global consistency.} A per-channel least-squares gain and bias, fitted over the whole frame, maps $\hat{r}_{\downarrow}$ onto $x_{lr}$, giving $\tilde{r}$; $\mathrm{PSNR}(x_{lr},\tilde{r})$ on 8-bit values must be at least $25$\,dB. The fit absorbs global changes of brightness and color, so the check responds to changes of structure.
    \item \emph{Regional consistency.} For each given region box, the PSNR inside the box must not fall more than $6$\,dB below the global PSNR. The reported experiments supply no region boxes, so this check is inactive and the battery consists of the three checks above.
\end{itemize}
A rejected draw is redrawn with the same prompt, up to three draws in total. The first accepted draw is used; if none is accepted, the draw with the highest global PSNR is kept.

\vspace{1mm}
\noindent\textbf{Statistics.} Table~\ref{tab:supp_battery} summarizes the battery on the MovieLQ-MS anchor bank. Of its $756$ anchors, $35$ are reused from an earlier run with the same prompt and battery; the statistics cover the other $721$. Every rejected first draw fails the global check, and $8$ of them are also re-framed. Redrawing recovers $30$ of the $39$ rejected anchors; for the other $9$, no draw is accepted. Figure~\ref{fig:supp_reflection_a} shows one example of each case.

\subsection{Execution B and Reflection B: Critic and Rollback}
\label{sec:supp_rollback}
\noindent\textbf{Critic.} $\Delta_{\mathrm{NIQE}}$ in Eq.~(6) of the main paper is the mean NIQE~\cite{supp-mittal2012making} of the reference-free run minus that of the anchored run, both over every fourth frame of the shot (frame indices divisible by four). For $\Delta_{\mathrm{DOVER}}$, the shot is cut from each output video and re-encoded with H.264 at CRF~$16$, the encoding shown to the raters (Sec.~\ref{sec:supp_data}). DOVER~\cite{supp-wu2023exploring} scores fragments sampled at random, so each shot clip is scored with four fixed seeds and the scores are averaged; on MovieLQ-MS the four scores of a shot differ by $0.014$ at the median and by $0.049$ at the $95$th percentile (maximum minus minimum over $193$ shot measurements), against $\sigma_{\mathrm{DOVER}}=0.0899$. Both datasets use $\sigma_{\mathrm{NIQE}}=0.921$ and $\sigma_{\mathrm{DOVER}}=0.0899$; $\tau$ is $1.67$ on MovieLQ-MS and $0.719$ on UGC-MS.

\begin{algorithm}[t]
\caption{Rollback of one flagged shot}
\label{alg:supp_rollback}
\footnotesize
\begin{algorithmic}[1]
\Require anchors $A$ of the shot; reference-free output $R$; rule $\in\{\text{gap},\text{NIQE}\}$; trigger $\tau$
\State $V_0 \gets \textsc{RunShot}(A)$;\; $Q_0 \gets Q(V_0, R)$ \Comment{re-run of the shot alone}
\For{$r = 1, 2$}
    \State $x \gets \textsc{Position}(\text{rule}, A, V_{r-1}, R)$
    \State \textbf{if} no position is admissible \textbf{then break}
    \State generate the anchor of frame $x$ through Reflection~A
    \State $A \gets A\cup\{x\}$;\; $V_r \gets \textsc{RunShot}(A)$;\; $Q_r \gets Q(V_r, R)$
    \State \textbf{if} $Q_r \ge \tau$ \textbf{then break}
    \State \textbf{if} $r = 1$ \textbf{and} $Q_1 \le Q_0$ \textbf{then break}
\EndFor
\State \Return the anchors of the version $V_i$ with the highest $Q_i$
\end{algorithmic}
\end{algorithm}

\vspace{1mm}
\noindent\textbf{Rollback.} Algorithm~\ref{alg:supp_rollback} lists the loop, which runs for every shot whose $Q$ in the full anchored run is below $\tau$. \textsc{RunShot} re-runs only the chunks of the shot. A partial run draws the noise of the VAE posterior in a different order than a full run, so every version is compared with a partial re-run of the shot with its original anchors ($V_0$), never with the full run. The two rules place an anchor as follows. The \emph{gap rule} takes the longest anchor-free stretch of the shot's chunks, bounded by anchors and chunk ends, and places the new anchor on the slot of its midpoint; a stretch shorter than two slots ($8$ frames) is not split. The \emph{NIQE rule} smooths the per-frame NIQE gain over the reference-free run, computed on every second frame, with a moving average over $\pm6$ frames, and places the anchor on the slot of its minimum, at least $16$ frames from every anchor of the shot. On MovieLQ-MS, we rerun the full clip with its final anchors only if rollback changes the anchor set. Otherwise, we use the initial anchored output. On UGC-MS, the re-runs were made for every shot and the loop was applied to them afterward, which gives the same result; the evaluated output is the full anchored run with each changed shot replaced, losslessly, by its kept version.

\subsection{API Cost and VSR Workload}
\label{sec:supp_agent_cost}
Table~\ref{tab:supp_agent_cost} estimates what each strategy in the comparison would cost if run separately. We attribute draws from the shared MovieLQ-MS anchor bank to each strategy that uses them, counting each anchor reused from an earlier run as one draw (Table~\ref{tab:supp_battery}). We use Google's \href{https://ai.google.dev/gemini-api/docs/pricing}{standard API rates} for December 2026. Gemini~3 Flash costs \$0.50 per million input tokens and \$3 per million output tokens. We estimate output token usage from four subsequent calls with the same prompt because the original runs did not record output token counts. A 2K Nano-Banana-Pro draw costs approximately \$0.137 in total, including about \$0.134 for the output image. The displayed per-draw rate is rounded.

\begin{table}[t]
    {%
    \centering
    \scriptsize
    \renewcommand{\arraystretch}{1.15}
    \setlength{\tabcolsep}{2pt}
    \caption{Estimated API charges and VSR workload per MovieLQ-MS clip for selected methods from Table~5 ($297$ frames, $480\times360$, $\times4$; mean over the ten clips). $K$: retained anchors; MLLM: Gemini~3 Flash calls; Draws: Nano-Banana-Pro calls, redraws included; Full: full-clip VSR runs; Re-runs: partial re-runs of a shot; Frames: frames processed by the VSR model; Critic: shot versions scored; API: estimated USD at list prices, excluding local computation. $^\dagger$SparkVSR-Agent.}
    \vspace{-8pt}
    \label{tab:supp_agent_cost}
    \begin{tabular*}{\columnwidth}{@{\extracolsep{\fill}}l c ccc ccc c@{}}
        \toprule
        Method & $K$ & MLLM & Draws & Full & Re-runs & Frames & Critic & API \\
        \midrule
        Uniform & 9 & -- & 10.1 & 1 & -- & 297 & -- & 1.38 \\
        Uniform & 17 & -- & 18.4 & 1 & -- & 297 & -- & 2.51 \\
        MLLM selection & 9 & 3.6 & 9.4 & 1 & -- & 297 & -- & 1.30 \\
        \;+ RB, gap rule$^\dagger$ & 10.3 & 3.6 & 11.8 & 2.5 & 3.6 & 980 & 12 & 1.63 \\
        \bottomrule
    \end{tabular*}
    \par}
\end{table}

Per clip, SparkVSR-Agent makes $3.6$ Gemini~3 Flash calls, one per shot with candidates. The nine initial anchors require $9.4$ image draws. Rollback tries $2.1$ additional anchors in $2.4$ draws and retains $1.3$. This gives $10.3$ retained anchors and $11.8$ draws, including $0.7$ redraws. Estimated API charges are \$1.63 per clip, including \$0.017 for selection, compared with \$1.38 and \$2.51 for uniform placement with $9$ and $17$ anchors, respectively.

Each clip requires an initial anchored run and a reference-free run. Five of the ten clips have revised anchors and require a final full run, giving $2.5$ full runs per clip on average. For the $1.5$ flagged shots per clip, rollback performs $3.6$ partial re-runs in total ($1.5$ baselines and $2.1$ trials), covering $237$ frames on average. The resulting VSR workload is $2.5\times297+237\approx980$ frames per clip, or $3.3$ times that of a single pass.

\section{Training Schedule for SparkVSR-Flash}
\label{sec:supp_flash}
We use the two stages in Sec.~3.5 and Fig.~4 of the main paper.

\noindent\textbf{Stage A.} We train the tiny VAE on eight NVIDIA H200 GPUs for 2,000 iterations with 33-frame clips at $640\times 320$ and a learning rate of $2\times 10^{-4}$. The weights for teacher reconstruction, flow warping and temporal supervision are $\lambda_p=0.5$, $\lambda_w=1$ and $\lambda_t=0.5$, respectively.

\noindent\textbf{Stage B.} We fine-tune the DiT on eight GPUs for 600 iterations with 33-frame clips, a total batch size of 16 and a learning rate of $5\times10^{-6}$. We retain the Stage-2 weights of SparkVSR-Pro ($\lambda_1=\lambda_2=1$, $\lambda_3=0.5$).

\section{Extended Quantitative Comparisons}
\label{sec:supp_quant}
\subsection{Keyframe Replacement Baselines}
\label{sec:supp_kf_replace}
Table~\ref{tab:supp_kf_replace} follows the protocol of the lower block of Table~3: the input crop of DiffIR2VR-Zero~\cite{supp-yeh2024diffir2vr} on UDM10~\cite{supp-yi2019progressive}, one PiSA-SR anchor of the first frame of each clip, and the same metrics. In~(a), DOVE~\cite{supp-chen2025dove} restores this crop with the settings used for Table~1. In~(b) the anchor replaces frame~$0$ of~(a). In~(c) RAFT~\cite{supp-teed2020raft} estimates the flow from each frame~$t$ of~(a) to frame~$0$, the anchor is warped along it, pixels that fail a forward--backward consistency check keep the value of~(a), and the others are blended with~(a) with weight $w_t=\exp(-t/T_b)$, $T_b\in\{4,16\}$; frame~$0$ of~(b) and~(c) is the anchor. Replacing frame~$0$ changes PSNR by $-0.09$\,dB and MUSIQ by $+0.08$ over all $32$ frames, and raises $E_{warp}$ of the pair $0{\rightarrow}1$ from $2.00$ to $5.95$ and its tLPIPS from $1.81$ to $18.14$. Blending lowers the tLPIPS of this pair to $3.78$ ($T_b=4$) and $2.19$ ($T_b=16$), while MUSIQ falls to $60.57$ and $60.53$ and PSNR to $26.30$ and $25.84$\,dB. The four DOVE rows stay between $60.53$ and $61.07$ in MUSIQ and at or below $0.588$ in DOVER. SparkVSR-Pro reaches $69.46$ and $0.666$ and the lowest tLPIPS ($1.55$ over all frames, $1.64$ for $0{\rightarrow}1$), with lower PSNR and SSIM and higher LPIPS and all-frame $E_{warp}$ than every DOVE row. Pasting the anchor into a reference-free output thus creates a jump at frame~$0$; blending removes most of the jump but leaves MUSIQ and DOVER far below SparkVSR-Pro.

\begin{table}[t]
    {%
    \centering
    \scriptsize
    \renewcommand{\arraystretch}{1.15}
    \setlength{\tabcolsep}{1pt}
    \caption{Keyframe replacement on UDM10~\cite{supp-yi2019progressive} under the protocol of the lower block of Table~3 (input crop of DiffIR2VR-Zero, one PiSA-SR anchor of the first frame). (a)~DOVE~\cite{supp-chen2025dove}; (b)~(a) with frame~$0$ replaced by the anchor; (c)~(a) blended with the anchor warped by RAFT~\cite{supp-teed2020raft}, weight $\exp(-t/T_b)$. $0{\rightarrow}1$: the pair of frames $0$ and $1$. $E_{warp}\times10^{3}$, tLPIPS${}\times10^{2}$. \textbf{Best} per column.}
    \vspace{-8pt}
    \label{tab:supp_kf_replace}
    \begin{tabular*}{\columnwidth}{@{\extracolsep{\fill}}l ccccccc cc@{}}
        \toprule
        & \multicolumn{7}{c}{All $32$ frames} & \multicolumn{2}{c}{$0{\rightarrow}1$} \\
        \cmidrule(lr){2-8} \cmidrule(l){9-10}
        Method & \makecell{PSNR\\$\uparrow$} & \makecell{SSIM\\$\uparrow$} & \makecell{LPIPS\\$\downarrow$} & \makecell{MUSIQ\\$\uparrow$} & \makecell{DOVER\\$\uparrow$} & \makecell{$E_{warp}$\\$\downarrow$} & \makecell{tLPIPS\\$\downarrow$} & \makecell{$E_{warp}$\\$\downarrow$} & \makecell{tLPIPS\\$\downarrow$} \\
        \midrule
        SparkVSR-Pro & 23.62 & 0.664 & 0.333 & \textbf{69.46} & \textbf{0.666} & 2.25 & \textbf{1.55} & 2.89 & \textbf{1.64} \\
        \dashedmidrule
        (a) DOVE & \textbf{26.43} & \textbf{0.772} & \textbf{0.268} & 60.99 & 0.588 & \textbf{1.77} & 1.65 & 2.00 & 1.81 \\
        (b) Replaced & 26.34 & 0.770 & 0.270 & 61.07 & 0.575 & 1.89 & 2.18 & 5.95 & 18.14 \\
        (c) $T_b=4$ & 26.30 & 0.768 & 0.272 & 60.57 & 0.578 & 1.81 & 1.79 & 2.20 & 3.78 \\
        (c) $T_b=16$ & 25.84 & 0.755 & 0.278 & 60.53 & 0.572 & 1.86 & 1.73 & \textbf{1.97} & 2.19 \\
        \bottomrule
    \end{tabular*}
    \par}
\end{table}

\begin{figure*}[!t]
  \centering
  \includegraphics[width=\textwidth]{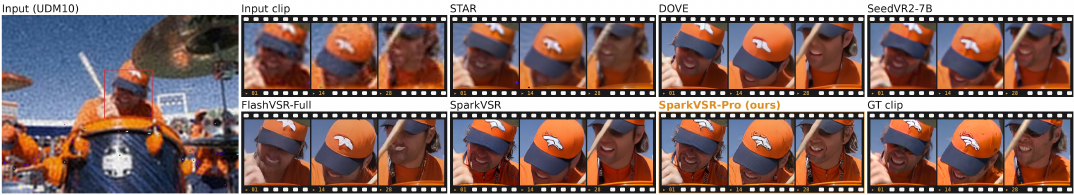}\\[3pt]
  \includegraphics[width=\textwidth]{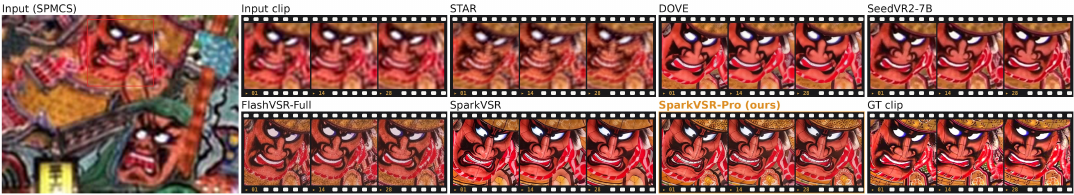}
  \vspace{-20pt}
  \caption{Additional comparisons on UDM10~\cite{supp-yi2019progressive} (top) and SPMCS~\cite{supp-tao2017detail} (bottom). The red box marks the region shown at three time steps for each method. SparkVSR and SparkVSR-Pro use a Nano-Banana-Pro anchor on the first frame.}
  \label{fig:supp_film_gt}
\end{figure*}

\subsection{Corrections to the Conference Evaluation}
\label{sec:conference_corrections}
\noindent\textbf{STAR on SPMCS.} In the conference paper~\cite{supp-yu2026sparkvsr}, the seven STAR entries for SPMCS inadvertently repeated the YouHQ40 results. Table~1 of the main paper reports the measurements from the SPMCS evaluation and updates the rankings accordingly. Reference-free SparkVSR achieves the highest SPMCS SSIM ($0.6237$).

\vspace{1mm}
\noindent\textbf{SeedVR2 on YouHQ40.} Both SeedVR2 variants produced $1440\times1440$ outputs for three square clips (\texttt{000}, \texttt{038}, and \texttt{039}) whose ground truth was $1080\times1080$. Center cropping compared misaligned regions. We resized the outputs for these clips to $1080\times1080$ using Lanczos resampling and recomputed PSNR, SSIM, and LPIPS with the same evaluation script. The other $37$ clips required no adjustment. The updated dataset averages are $23.31$\,dB, $0.6594$, and $0.2621$ for SeedVR2-3B and $23.38$\,dB, $0.6678$, and $0.2441$ for SeedVR2-7B, respectively. We retained the four no-reference scores computed on the original outputs.

\begin{figure*}[!t]
  \centering
  \includegraphics[width=\textwidth]{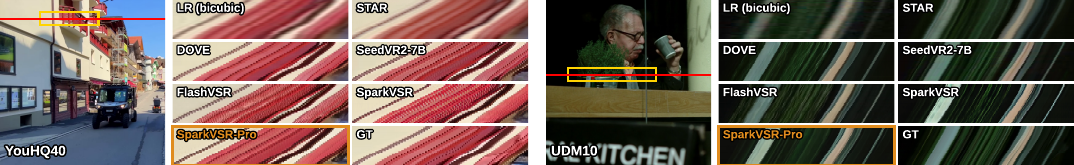}
  \vspace{-20pt}
  \caption{$X$--$T$ slices on YouHQ40~\cite{supp-zhou2024upscale} (left) and UDM10~\cite{supp-yi2019progressive} (right). Each frame crop shows the scanline (red) and the slice window (yellow); the strips stack that window of the scanline in every frame, time running downward. Both SparkVSR models use the PiSA-SR reference.}
  \label{fig:xt_slice}
  \vspace{-8pt}
\end{figure*}

\section{Additional Visual Comparisons}
\label{sec:supp_vis}

Figure~\ref{fig:supp_film_gt} complements the YouHQ40 and MovieLQ examples in Fig.~5 of the main paper. The two additional sequences have ground truth, allowing direct comparison of fine detail across frames. On UDM10, the reference-guided models recover the logo on the cap. On SPMCS, they preserve the printed patterns on the lantern that several baselines blur or deform.

\section{Training Ablations and Temporal Consistency}
\label{sec:supp_ablate}
We first isolate two training choices inherited from SparkVSR~\cite{supp-yu2026sparkvsr}, then compare the temporal behavior of SparkVSR and Pro under the same reference conditions.

\subsection{Two Training Stages}
\label{sec:supp_stages}
Table~\ref{tab:ablation_training} compares the conference model after Stage~1 and after both stages on UDM10. Stage~1 alone gives the highest PSNR and SSIM ($26.73$\,dB without a reference) but low perceptual quality. Adding Stage~2 raises MUSIQ, CLIP-IQA, FasterVQA and DOVER in all three modes, at a PSNR cost of $0.1$\,dB without a reference and $0.8$--$0.9$\,dB with one.

\begin{table}[t]
    {%
    \centering
    \footnotesize
    \renewcommand{\arraystretch}{1.3}
    \setlength{\tabcolsep}{2pt}
    \caption{Two training stages on UDM10~\cite{supp-yi2019progressive} (conference model). NBP: Nano-Banana-Pro. \textbf{Best} and \underline{second best} are highlighted.}
    \vspace{-8pt}
    \label{tab:ablation_training}

    \begin{tabularx}{\columnwidth}{l *{6}{Y}}
        \toprule
        & \multicolumn{3}{c}{SparkVSR (Stage~1)} & \multicolumn{3}{c}{SparkVSR (Stages~1+2)} \\
        \cmidrule(lr){2-4} \cmidrule(lr){5-7}
        Metric & Ref-free & NBP & PiSA & Ref-free & NBP & PiSA \\
        \midrule
        PSNR$\uparrow$     & \textbf{26.73} & 24.53 & 24.35 & \underline{26.62} & 23.70 & 23.43 \\
        SSIM$\uparrow$     & \textbf{0.778} & 0.707 & 0.698 & \underline{0.776} & 0.681 & 0.671 \\
        LPIPS$\downarrow$  & \underline{0.330} & 0.338 & 0.354 & \textbf{0.283} & 0.338 & 0.355 \\
        MUSIQ$\uparrow$    & 44.04 & 62.57 & 63.67 & 55.79 & \underline{66.16} & \textbf{67.52} \\
        CLIP-IQA$\uparrow$ & 0.331 & 0.474 & 0.537 & 0.430 & \underline{0.550} & \textbf{0.625} \\
        FasterVQA$\uparrow$& 0.656 & \underline{0.824} & 0.789 & 0.754 & \textbf{0.836} & 0.820 \\
        DOVER$\uparrow$    & 0.439 & \underline{0.642} & 0.609 & 0.549 & \textbf{0.690} & 0.641 \\
        \bottomrule
    \end{tabularx}
    \par}
\end{table}

\subsection{Reference-Dropout Probability}
\label{sec:supp_pdrop}
The reference-dropout probability $p_{drop}$ is the training-time counterpart of the inference-time reference-free guidance (RFG) scale: both control how strongly the model attaches to the keyframe anchor. Table~\ref{tab:ablation_pdrop} ablates $p_{drop}$ on UDM10. A larger $p_{drop}$ raises PSNR and SSIM in both modes, while CLIP-IQA and FasterVQA vary by about $0.03$ at most. We keep $p_{drop}=0.1$ of the conference model, so that SparkVSR-Pro and SparkVSR share the Stage-1 model.

\begin{table}[t]
    {%
    \centering
    \scriptsize
    \renewcommand{\arraystretch}{1.15}
    \setlength{\tabcolsep}{3.4pt}
    \caption{Ablation of the reference-dropout probability $p_{drop}$ on UDM10~\cite{supp-yi2019progressive} (conference model). NBP: Nano-Banana-Pro. The adopted setting is in \textbf{bold}.}
    \vspace{-8pt}
    \label{tab:ablation_pdrop}
    \begin{tabular}{c cccc cccc}
        \toprule
        \multirow{2}{*}{$p_{drop}$} & \multicolumn{4}{c}{Reference-free} & \multicolumn{4}{c}{NBP reference} \\
        \cmidrule(lr){2-5} \cmidrule(lr){6-9}
        & PSNR$\uparrow$ & SSIM$\uparrow$ & \makecell{CLIP-\\IQA$\uparrow$} & \makecell{Faster\\VQA$\uparrow$}
        & PSNR$\uparrow$ & SSIM$\uparrow$ & \makecell{CLIP-\\IQA$\uparrow$} & \makecell{Faster\\VQA$\uparrow$} \\
        \midrule
        \textbf{0.1} & 26.62 & 0.7756 & 0.4303 & 0.7535 & 23.70 & 0.6807 & 0.5501 & 0.8357 \\
        0.2          & 26.70 & 0.7859 & 0.4016 & 0.7656 & 23.80 & 0.6824 & 0.5688 & 0.8438 \\
        0.5          & 26.78 & 0.7886 & 0.4198 & 0.7360 & 24.33 & 0.7094 & 0.5379 & 0.8476 \\
        \bottomrule
    \end{tabular}
    \par}
\end{table}

\subsection{Temporal Profiles}

To inspect temporal consistency directly, Fig.~\ref{fig:xt_slice} stacks one image row of every frame into an $X$--$T$ slice, with time running downward, on moving content from YouHQ40 and UDM10. A temporally consistent result reproduces the smooth trajectories of the ground truth, whereas frame-to-frame flicker breaks them up. STAR keeps the trajectories continuous but blurs them. FlashVSR and the conference SparkVSR restore sharp detail but flicker: the stripes in the YouHQ40 example shimmer, and on UDM10 the conference model adds thin streaks that are absent from the ground truth. SparkVSR-Pro removes both and follows the ground-truth trajectories closely, the visual counterpart of its lower $E_{warp}$ than the conference model (Tables~1 and~4).

\section{Multi-Shot Datasets and Human Evaluation}
\label{sec:supp_data}

\subsection{Source Videos and Data Splits}

\vspace{1mm}
\noindent\textbf{MovieLQ-MS.} The ten clips are drawn from two Technicolor features in the U.S. public domain, \emph{A Star Is Born} (1937) and \emph{The Snows of Kilimanjaro} (1952), neither used in MovieLQ. Each clip has $297$ frames at $480\times360$ and $23.976$\,fps; the $42$ shots ($2$--$5$ per clip, $40$--$235$ frames each) are separated by hard cuts without cross-dissolves and cover text and signage, faces, crowds, architecture, motion and natural texture. Without high-quality ground truth, the dataset is evaluated with no-reference and temporal metrics and with human preference.

\vspace{1mm}
\noindent\textbf{UGC-MS.} The $24$ clips ($297$ frames, $30$\,fps) are built from $68$ source videos of the YouTube UGC dataset~\cite{supp-wang2019youtube} in eight categories, restricted to real camera footage with hard cuts and without overlays, fades or fast motion; they contain $81$ shots. The $480\times270$ inputs are generated from the $1920\times1080$ ground truth with the degradation pipeline of RealBasicVSR~\cite{supp-chan2022investigating}. The clips are split by source video into a calibration split ($12$ clips, $41$ shots), used only to fit the rollback threshold, and a test split ($12$ clips, $40$ shots), which is never used for fitting. Both datasets use $297=8\times37+1$ frames per clip, the $8k{+}1$ form of the training clips ($33$ frames in Stage~1, $17$ in Stage~2).

\vspace{1mm}
\noindent\textbf{Data availability.} For both datasets we will release manifests recording the provenance, license and frame range of every source, together with shot boundaries, splits, the UGC-MS degradation configuration and all processing and evaluation scripts. UGC-MS uses only CC~BY sources and will be released with attribution, and MovieLQ-MS only films in the U.S. public domain, so both datasets will be released in full.

\subsection{Evaluation Protocol}

\noindent\textbf{Shared anchor bank.} All arms use SparkVSR-Pro ($\times4$, RFG scale $1$) with shot-aligned chunks of up to $192$ frames and an $8$-frame overlap within longer shots; MLLM selection uses Gemini~3 Flash unless stated otherwise. Anchors come from Nano-Banana-Pro on MovieLQ-MS and from PiSA-SR~\cite{supp-sun2025pixel} on UGC-MS, and within a dataset all arms draw from the same anchor bank of restored frames, so they differ only in anchor count and placement. Reflection~A rejects $39$ of the $721$ initial MovieLQ-MS draws ($5.4\%$); redrawing recovers $30$, and the other nine keep the best of three draws. We report NIQE, MUSIQ, DOVER and $E_{warp}$, plus CLIP-IQA on MovieLQ-MS and PSNR, LPIPS and tLPIPS on UGC-MS, averaged over clips; $E_{warp}$ excludes frame pairs across shot cuts.

\subsection{Human Evaluation}

Each dataset was rated by ten raters with diverse academic or professional backgrounds, none of them an author of this paper; they worked independently, without discussing the samples, and with identical instructions. Each trial showed two synchronized outputs of the same shot, encoded with H.264 at CRF~$16$, with method identities hidden; raters could switch between them, view them side by side or against the LR input, and replay at will, and left--right placement and trial order were randomized for every rater. Ratings used a five-point scale from $-2$ (strong preference for the reference-free, or pre-rollback, output) through $0$ (no preference) to $+2$ (strong preference for the reference-guided, or post-rollback, output), with directions assigned after rating; neither objective scores nor the ground truth were shown. On MovieLQ-MS, raters judged recovered detail, artifacts and temporal stability in $58$ trials: the $42$ MLLM-selected vs.\ reference-free shots and $16$ before/after-rollback pairs covering every shot a rollback rule changes. The gap rule changes $8$ shots and the NIQE rule the same $8$ and two more; on two of the shared shots both rules add the same anchor, so each of these two shots has one pair that serves both rules. Inter-rater agreement is moderate (Krippendorff's $\alpha=0.52$, interval). On UGC-MS, raters compared the MLLM-selected and reference-free outputs of the $41$ calibration shots, which serve only to fit the threshold.

We average the ten ratings per pair and label a shot clearly improved if at least five raters assign $+2$. We use this binary label for the ROC analysis and the mean rating for the rank correlation in Table~6.

\section{Additional Analysis of SparkVSR-Agent}
\label{sec:supp_eval}
\subsection{Choosing the Anchor Budget}

\begin{figure}[t]
  \centering
  \includegraphics[width=\columnwidth]{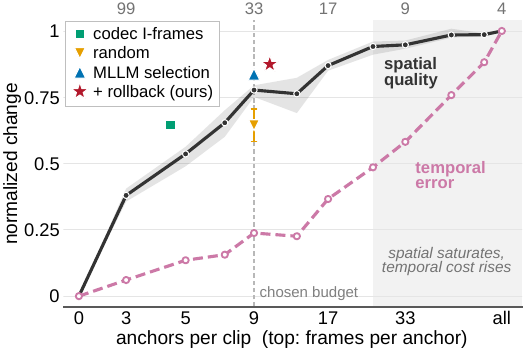}\vspace{-8pt}
  \caption{\textbf{Spatial gain vs.\ temporal cost of the anchor budget on MovieLQ-MS.} Each metric is normalized from the reference-free run ($0$) to an anchor at every latent slot ($1$). Curves: uniform placement, with spatial quality the mean of NIQE, MUSIQ, CLIP-IQA and DOVER (band: their range) and temporal error $E_{warp}$. Markers: the other selectors on the spatial scale (random: mean${}\pm{}$std over three seeds).}
  \label{fig:agent_budget}
\end{figure}

The uniform rows of Table~5 sweep $3$ to $25$ anchors per clip, and Fig.~\ref{fig:agent_budget} extends the sweep to an anchor at every latent slot (${\approx}76$ per clip). Spatial quality rises steeply up to $9$ anchors and then flattens: the first $9$ improve DOVER by $0.152$ and NIQE by $1.58$ over the reference-free run and reach $78\%$ of the spatial gain of an anchor at every slot (Fig.~\ref{fig:agent_budget}), whereas increasing the budget to $17$ adds only $0.015$ and $0.16$. The warping error instead rises with the anchor count (Spearman $\rho\ge0.91$ on each of the ten clips), from $0.430$ for the reference-free run to $0.492$ at $9$ anchors and $0.689$ at every slot ($\times10^{3}$); it still grows from $0.556$ to $0.689$ beyond $25$ anchors, where spatial quality is flat, so the rise is not a side effect of sharper output. We therefore fix the budget at $9$ anchors per clip (one per $33$ frames, ${\approx}1.4$\,s), which secures $78\%$ of the spatial gain at $24\%$ of the increase in warping error, and leave the planner to decide where they go; the dip at $13$ anchors, behind $9$ on NIQE and DOVER, already shows that placement matters.

\subsection{Robustness to the Choice of MLLM}

\begin{table}[t]
    {%
    \centering
    \footnotesize
    \renewcommand{\arraystretch}{1.12}
    \setlength{\tabcolsep}{2.5pt}
    \caption{Keyframe selection on MovieLQ-MS by three MLLMs ($9$ anchors per clip): mean${}\pm{}$std over three runs; $E_{warp}\times10^{3}$.}
    \vspace{-8pt}
    \label{tab:agent_mllm}
    \begin{tabularx}{\columnwidth}{@{}l *{5}{Y}@{}}
        \toprule
        MLLM & NIQE$\downarrow$ & MUSIQ$\uparrow$ & C-IQA$\uparrow$ & DOVER$\uparrow$ & $E_{warp}\downarrow$ \\
        \midrule
        Gemini~3 Flash & 4.878{\tiny$\pm$0.021} & 58.11{\tiny$\pm$0.10} & 0.460{\tiny$\pm$0.002} & 0.750{\tiny$\pm$0.003} & 0.523{\tiny$\pm$0.001} \\
        Kimi-K3        & 4.887{\tiny$\pm$0.045} & 57.83{\tiny$\pm$0.45} & 0.460{\tiny$\pm$0.004} & 0.745{\tiny$\pm$0.003} & 0.520{\tiny$\pm$0.003} \\
        Qwen3-VL-32B   & 4.878{\tiny$\pm$0.000} & 57.88{\tiny$\pm$0.00} & 0.457{\tiny$\pm$0.000} & 0.746{\tiny$\pm$0.001} & 0.533{\tiny$\pm$0.000} \\
        \bottomrule
    \end{tabularx}
    \par}
\end{table}

We repeat MLLM selection three times with each of three models (Table~\ref{tab:agent_mllm}): Gemini~3 Flash~\cite{supp-google2025gemini3flash} and Kimi-K3~\cite{supp-moonshot2026kimik3} through an API, and the open-weight Qwen3-VL-32B~\cite{supp-qwen2025qwen3vl} (FP8) on one local GPU. All nine runs return valid choices for every candidate row and outperform uniform placement at the same budget on all four spatial metrics. All models decode at temperature $0$; the locally served Qwen3-VL-32B then returns almost the same anchors in every run, so its spread in Table~\ref{tab:agent_mllm} is close to zero. The models' margin over random placement, at least $0.38$ in NIQE and $0.036$ in DOVER, far exceeds the spread between models, at most $0.009$ and $0.005$, and all models rarely pick the least sharp candidate of a row ($9$--$13\%$ of their picks, against $25\%$ for random choice). Content-aware selection thus does not depend on a proprietary model.

\subsection{Calibration of the Rollback Trigger}
\begin{figure}[t]
  \centering
  \includegraphics[width=\columnwidth,trim=0 4pt 0 0,clip]{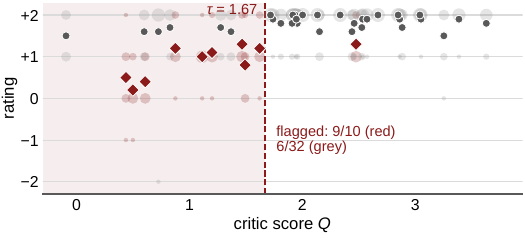}\vspace{-8pt}
  \caption{\textbf{Testing the rollback trigger.} Each column is a shot of MLLM selection before rollback: faint dots are the ratings of the ten raters (area: number of raters), the marker their mean; red: fewer than half of the raters gave $+2$. Shots in the shaded region $Q<\tau$ are flagged, and the counts give the flagged fraction of each group.}
  \label{fig:agent_threshold}
\end{figure}

Figure~\ref{fig:agent_threshold} shows the ratings and the critic score for the 42 pre-rollback MovieLQ-MS shots. With the full calibration set, Youden's $J$ gives $\tau=1.67$. The critic flags 9 of 10 insufficiently improved shots and 6 of 32 clearly improved shots. Leaving out one clip at a time gives thresholds from $1.62$ to $1.72$. On the held-out clips, the critic detects 8 of 10 insufficiently improved shots with the same six false triggers. The one additional miss does not affect the final result because the extra anchor fails to raise that shot's score. Consequently the retained anchor count and the saving relative to uniform placement at 17 anchors remain unchanged.

\renewcommand{\refname}{Supplementary References}
\begingroup
\renewcommand{\footnotesize}{\fontsize{7.75bp}{8.6bp}\selectfont}

\endgroup

\end{document}